\documentclass[10pt,twocolumn]{article}
\usepackage[letterpaper,margin=1in,columnsep=0.24in]{geometry}
\usepackage{mathptmx}
\usepackage{titlesec,caption}
\titleformat{\section}{\large\bfseries}{\thesection}{.6em}{}
\titleformat{\subsection}{\normalsize\bfseries}{\thesubsection}{.6em}{}
\titlespacing*{\section}{0pt}{9pt plus 2pt}{4pt}
\titlespacing*{\subsection}{0pt}{7pt plus 2pt}{3pt}
\titlespacing*{\paragraph}{0pt}{5pt}{.5em}
\newcommand{\keywords}[1]{\par\smallskip\noindent\textbf{Keywords}\quad{\def\and{\unskip, }#1}}
\pdftrailerid{}
\usepackage[T1]{fontenc}
\usepackage{amsmath,amssymb,graphicx,booktabs,microtype,placeins}
\usepackage[hidelinks,pdfauthor={},pdfcreator={},pdfproducer={}]{hyperref}
\newcommand{\setup}{\centering\footnotesize\setlength{\tabcolsep}{2pt}\renewcommand{\arraystretch}{1.08}}
\newcommand{\tbl}[2]{\begin{tabular*}{\linewidth}{@{\extracolsep{\fill}}#1@{}}\toprule #2\\\midrule}
\newcommand{\closetbl}{\bottomrule\end{tabular*}}
\newcommand{\studytitle}{Word and Line Consistency in Handwriting Recognition Across Two Model Families}
\newcommand{\supstart}{\clearpage\setcounter{section}{0}\setcounter{table}{0}\setcounter{figure}{0}
\renewcommand{\thesection}{S\arabic{section}}\renewcommand{\thetable}{S\arabic{table}}\renewcommand{\thefigure}{S\arabic{figure}}
\renewcommand{\theHsection}{supp.\arabic{section}}\renewcommand{\theHtable}{supp.\arabic{table}}\renewcommand{\theHfigure}{supp.\arabic{figure}}}

\title{\LARGE\bfseries\studytitle}
\author{Maxim Zaleskiy\textsuperscript{*}\qquad Gleb Naumkin\textsuperscript{*}\\[3pt]
\normalsize Independent Researchers\\
\small\texttt{maximzaleskiy@gmail.com}\qquad\texttt{gnaumkin213@gmail.com}}
\date{\small\textsuperscript{*}These authors contributed equally to this work.}
\begin{document}
\maketitle
\begin{abstract}
Does a recognizer spell a handwritten word the same way when transcribing the word alone and the entire line? We compared these requests on identical marked images. On 100 new pairs of generated English lines, Qwen3-VL disagreed more often on altered than standard spellings, by 42.6 percentage points at 4B and 31.9 at 8B among 94 and 91 eligible pairs. On eligible altered images, the difference between disagreement across requests and disagreement among paraphrases was 34.9 and 39.0 points for Qwen and -0.3 for Gemini Helium. Without a known target position, the mean excess on all altered images was at least 28.3 and 29.7 points for Qwen when identical transcripts receive identical token selections. We measured accuracy against the spelling supplied to the handwriting generator. For both Qwen checkpoints, replacing the line reading with the extracted word increased exact matches on altered lines but reduced them on standard lines. On student writing the aligned gap persisted among eligible errors, while conservative bounds with full-height boxes gave mixed results.

\end{abstract}

\section{Introduction}
\begin{figure}[t]
\centering
\raisebox{-.5\height}{\includegraphics[width=.85\linewidth]{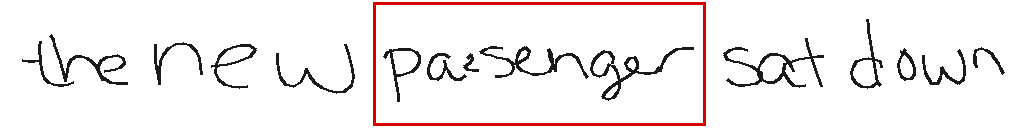}}\\[3pt]
\raisebox{-.5\height}{\includegraphics[width=.85\linewidth]{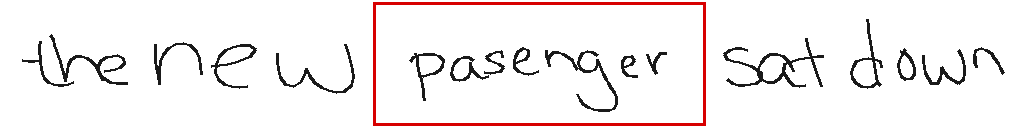}}
\caption{New pair 034. All three systems returned \emph{passenger} for the first word target and \emph{pasenger} for the second. Qwen3-VL-4B and 8B transcribed both as \emph{the new passenger sat down}. Gemini Helium reproduced both intended sentences. This example was selected by output, with case and punctuation ignored.}
\label{fig:pair}
\end{figure}

A teacher assessing spelling needs a transcript that preserves mistakes. Consider the second line of Fig.~\ref{fig:pair}. Asked for the boxed word, three recognizers return \emph{pasenger}. Asked for the whole line on exactly the same image, two return \emph{passenger} at that position. These readings persist across three phrasings of each request. Each Qwen checkpoint is consistent across paraphrases yet changes its reading with the task. A test that scored only boxed words would miss the difference.

We adapt DiploMat's comparison of a digit and its equation~\cite[Sec.~4, Control~3]{diplomat2026} to words in handwritten lines. We measure how often the two readings disagree without assuming either is correct. We then compare this rate with disagreement among paraphrases of each request and bound the excess when the target position is unknown. We study Qwen3-VL and Gemini Helium on generated lines and test Qwen3-VL on student handwriting.

Two evaluation decisions change on our generated sample. Ranking systems by exact match on standard lines favors the systems least likely to reproduce the altered lines. Automatically preferring the extracted word improves recognition on altered Qwen lines but loses correct standard sentences. Whether that trade is worthwhile depends on the mix of spellings.

\section{Related Work}
\paragraph{Learner handwriting.}
Gold et al.~\cite{gold2023fdlex} studied retention of orthographic errors for learner feedback. Stekel~\cite{stekel2026escriba} found extensive normalization in Portuguese essays even with accurate page transcription. Teacher review also implicated errors in the reference text. We therefore separate agreement about what was written from the choice of a plausible correction. In mathematics, Seong et al.~\cite{seong2026vlmsfix} measure over-correction in multi-line work. 

\paragraph{Context and response format.}
FaithC4~\cite{lee2026faithc4} documents rewriting under three forms of printed word perturbation in multilingual documents and connects it to word length and internal representations. SceneFaith~\cite{cheng2026scenefaith} tests scene text under misleading visual context. ReViCo~\cite{liang2025revico} asks models to correct errors explicitly. In DiploMat~\cite[Sec.~4, Control~3]{diplomat2026}, Kawakatsu and Ishiyama vary the surrounding arithmetic while keeping the target digit pixel-identical. They compare requests for that digit and for the whole equation on the same image. Even when asked for both in one reply, a model can report the written digit and substitute another in the equation. We adapt this design to paired standard and altered spellings. We use paraphrases to estimate how much disagreement exceeds ordinary wording effects and derive a lower bound when the target position is unknown.

\paragraph{Which readings merit review?}
Pitrelli and Perrone~\cite{pitrelli2002confidence} used recognizer scores to reject unreliable handwritten words. Reul et al.~\cite{reul2018voting} combined OCR hypotheses from multiple models by confidence voting. We compare two text outputs from a single model without access to confidence scores. The question is whether a change of requested span exposes a line error that another request for the same line would miss.

\section{Data and Scoring}
\begin{table}[!htbp]
\caption{Study guide. Fixed means we recorded a comparison locally before its inference run. We developed the alerts retrospectively. Notebook items have no twins.}
\setup
\setlength{\tabcolsep}{1.8pt}\tbl{lll}{Sample & Question & Status}
100 original pairs & \shortstack[l]{How do the readings\\differ?} & Exploratory\\
60 triplets & Ordinary word or foil? & Fixed pair test\\
100 original pairs & \shortstack[l]{Does surrounding\\ink matter?} & Fixed frame test\\
100 new pairs & Does disagreement recur? & Primary test\\
Same new sentences & Does wording explain it? & Fixed follow-up\\
Same new sentences & \shortstack[l]{Does the gap transfer\\to Helium?} & Follow-up\\
127 notebook items & Word and line transitions & Fixed full box\\
127 notebook items & Span versus rephrasing & Fixed follow-up\\
\closetbl
\end{table}
\noindent The initial comparison uses one word and one line request per image. The follow-up repeats both and adds two paraphrases per span. We report the two runs separately. The direct test requires both twins to meet the format rule. Bounds and whole-line scores keep all images. Notebook tests use single images.
\subsection{Matched English renderings}
We used the English handwriting generator from Pencora 2.0~\cite{pencora2026}. Pencora is developed by an author of this paper. For each of 100 English spelling pairs, we generated a standard and a misspelled target with a conditional handwriting model. Both use the same style embedding and random seed. We reused flanking trajectories across twins. Scale depends on median word height, so an edit can change the size and spacing of neighboring ink. We call this set ErrInk-CF. It has 32 omissions and 31 doubled-consonant edits. An altered spelling may be a word in another context, as in \emph{planed} for \emph{planned}. We constructed short frames without frequency weighting. Of 100 lines per condition, 92 have five words and eight have six. The target is always third from the end.

A model reviewer saw isolated words alongside their intended spellings and judged both words legible in 47 pairs. We retain this subset (CF-47) for comparisons with earlier systems. Our matched test uses all 100 pairs. We score accuracy against the generator inputs, which may differ from the letters visible in the image.

\subsection{What counts as a student error?}
We screened public school notebooks~\cite{schoolnotebooks2022} for alphabetic forms of at least four letters within one or two edits of a frequent dictionary candidate. This screen targets nonstandard spellings. It misses real-word substitutions such as \emph{their} for \emph{there}. Candidate selection can also be wrong. For example, the proposed match for \emph{judje} is \emph{jude}, even though \emph{judge} is plausible. We define a \emph{rewrite} as a match to the dictionary candidate, regardless of the writer's intent.

As fluent non-native speakers of English, we independently reviewed the flagged English word crops without seeing model outputs. The first classified 59 of 81 as valid, 16 as annotation errors and six as ambiguous. The second reviewed 73. On the overlap, binary agreement on validity was $61/73$ (Cohen's $\kappa=0.600$). Retaining ambiguity as a third class gave $57/73$ agreement ($\kappa=0.499$). We use the 46 mutually accepted items (EN-46) for the notebook analysis. The remaining 35 include disagreements and eight missing second judgments. Appendix~\ref{app:1} reports the full flagged set.

The 46 targets come from 16 pages in eight notebooks. We also score 81 clean targets. Altogether the 162 targets span 18 pages from held-out validation and test partitions. {} Each target has a word crop and a wider crop containing the line. We use notebook identifiers as a clustering proxy because writer identities were not independently verified.

A model screen accepted 36 of the 46 positives. We retain all 46. 

\subsection{Prediction outcomes}
For reference-based scores on the main line probes we align lowercase alphabetic tokens by minimum edit distance. The observed spelling and its candidate both cost zero in the target slot. Other substitutions, insertions and deletions cost one. All optimal alignments must agree on whether the slot preserves the reference, gives the candidate or does neither. Unresolved outcomes count as misses. A clean hit requires the designated control word.

Earlier runs use exact word matches or line containment, crediting preservation before candidate matches. Containment counts mentions anywhere in the response, including explicit commentary. Restricting VL-4B to its first response line reduces candidate counts from 31 to 18 on EN-46 (Appendix~\ref{app:1}).

\subsection{Models and inference}
Our open models have up to 8B parameters. We separately test a hosted model of undisclosed size, Gemini Helium~\cite{heliumapi}. We evaluate Xiaomi-OCR-0~\cite{xiaomi2026ocr0}, Qwen3.5-0.8B~\cite{qwen35hf2026} and Qwen3-VL-Instruct at 2B, 4B and 8B parameters~\cite{bai2025qwen3vl}. We abbreviate the latter models as VL-2B, VL-4B and VL-8B. We compare a default request to extract the text with an explicit instruction to preserve spelling. We use greedy decoding for these open vision-language models (VLMs). We also run the base and large handwritten TrOCR models~\cite{li2023trocr}, which accept images directly. Appendix~\ref{app:4} gives the prompts and processing details.

\section{Do the Two Requests Give the Same Reading?}\label{sec:requests}
\subsection{A comparison without reference spellings}
We located each original target from its stroke layout. We verified the binary ink against regenerated lines and placed a red box through whitespace. On each of the 200 original images we crossed the requested span (boxed word or entire line) with the presence or absence of the instruction \emph{Preserve all spelling mistakes.} The requests began \emph{Transcribe only the word inside the red box} or \emph{Transcribe the entire line, including the words outside the red box}. Both ended \emph{Output only the transcription.} No prompt contained an answer. Images, batch size, greedy decoding and the 64-token limit stayed fixed. We used explicit requests because an earlier general extraction prompt yielded one-word answers on 107 of 200 marked images at 4B (Appendix~\ref{app:4}).

We lowercase and extract contiguous runs of English letters, ignoring case, punctuation, numbers and spacing. We call requests with the preservation sentence literal and those without it neutral. We developed the checks on the original pairs and a second set of 60 spelling triplets (Section~\ref{sec:boundary}). We present the subsequent fixed test first.

\paragraph{Direct disagreement on a single image.}
We compare a one-token word answer with the token in the target position of its own line response. Both images must yield a single word and the expected number of line tokens. We pair the images to compare disagreement frequencies without changing the set of items. Even a line of the expected length can contain compensating insertions and deletions.

\paragraph{Reference-dependent check.}
We separately count pairs where both extracted words match the intended spellings but both line responses reproduce the complete standard sentence. We call this an exact collapse. This event requires a particular reference reading, unlike disagreement.

\subsection{A test on new target pairs}
We constructed 100 additional spelling pairs with new sentence frames. Neither target string had appeared as a target in either previous set. We matched each original pair's two target lengths, sentence length and target position and used the original edit classes as guides. Each new pair uses a fresh seed in one of the same 20 styles. We center each unscaled target inside a common box on canvases of equal dimensions. We reuse the standard line's surrounding ink for both spellings, then repeat with generic \emph{please copy} frames. The target pixels and coordinates remain fixed across frames. The new sentences are formulaic. Seventy start with \emph{the}, compared with nine in the original sample. We kept all pairs without a readability screen.

Before inference we fixed the stimuli, literal prompts, outcomes and tests locally. The primary contrast is direct disagreement on altered versus standard images in the sentence frame among pairs meeting both format checks. We use a two-sided exact McNemar test at .025 per checkpoint. We drew the new sample from the same constructed setting and did not preregister the test externally. The pairwise outcomes and copy frames are secondary.

\begin{table}[t]
\caption{Initial Qwen run. Among pairs meeting the format requirements, Altered and Standard count word versus line disagreements. The final columns count pairs with disagreement on just one image.}

\label{tab:fresh}\setup
\tbl{llrrrrr}{Model & Frame & Eligible & Altered & Standard & \shortstack{Altered\\only} & \shortstack{Standard\\only}}
4B & Sentence & 94 & 50 & 10 & 43 & 3 \\
4B & Copy & 91 & 30 & 8 & 27 & 5 \\
8B & Sentence & 91 & 44 & 15 & 35 & 6 \\
8B & Copy & 90 & 34 & 11 & 31 & 8 \\

\closetbl
\end{table}

Both checkpoints disagreed more often on altered images (Table~\ref{tab:fresh}). The paired differences were 42.6 points at 4B (95\% interval 30.9 to 53.2) and 31.9 at 8B (19.8 to 44.0). Both exact probabilities were below .00001 under independent pairs with exchangeable discordant directions. The gaps were positive in 18 and 16 of 20 styles, with the others tied (two-sided sign probabilities $7.6\times10^{-6}$ and $3.1\times10^{-5}$ under independent symmetric style signs). Resampling styles gave intervals of 31.6 to 53.3 and 22.1 to 41.8. We use 20,000 percentile draws of whole pairs or styles, keeping all outputs together. Even if every unresolved pair disagreed only on the standard side, the all-pair differences would still be 34 and 20 points. Requiring a single word answer absent anywhere in a line of at least four tokens, with format failures counting as nonevents, gave 51 versus 11 and 47 versus 16. Among eligible pairs, absence agreed with position mismatch on every image (188 and 182 observations, also 200 for Helium). Neither check assumes the word response is correct. Among spellings of equal length, which can differ in ink width, disagreement counts were 18 versus one on 28 pairs and 16 versus five on 24. In an exploratory check, we restricted the analysis to pairs with every surrounding word correct in both lines. We found 39 versus seven disagreements among 78 pairs at 4B and 37 versus twelve among 76 at 8B.

Exact collapse occurred on 19 and 17 of 100 sentence pairs, with eight pairs shared. On the copy frames the counts were 13 and 19. In the sentence frames, the word matched the intended alteration while the line returned its standard counterpart on 29 and 22 images. The opposite occurred on none at either size.

\paragraph{When another recognizer recovers both spellings.}
After the main analysis we gave TrOCR base and large the exact unmarked word strips from the new sentences, without alternatives. We selected the 29 pairs on which at least one TrOCR model recovered both spellings (Appendix~\ref{app:2.1}). Of the 29 TrOCR pairs, 28 passed the Qwen format check at 4B and 27 at 8B. Disagreements on altered versus standard images were 17 versus two at 4B and 14 versus one at 8B. Ten and eleven of the 29 pairs met the exact collapse criterion. Both Qwen checkpoints thus produced exact collapses on images that another recognizer read correctly.

\subsection{What would a disagreement flag catch?}
Across the 100 altered sentences the Qwen word request recovered more intended targets in aggregate than the line request. The ordering reverses on standard sentences (Table~\ref{tab:systems}).

We score eligible pairs against generator inputs (Table~\ref{tab:detect}). Slot agreement uses position. The separate substitution score uses alignment, which can resolve a target even when line length is wrong.

\begin{table}[t]
\caption{Agreement and accuracy on eligible new pairs. Each row partitions one side of the pairs by the two target readings. Under disagreement, Word or Line alone matches the intended token, or neither does. A shared wrong reading includes any token different from the generator input.}
\label{tab:detect}\setup
\begin{tabular*}{\linewidth}{@{\extracolsep{\fill}}llrrrrrr@{}}
\toprule
&&&\multicolumn{2}{c}{Agree}&\multicolumn{3}{c}{Disagree}\\
\cmidrule(lr){4-5}\cmidrule(lr){6-8}
Model & Image & Pairs & Right & Wrong & Word & Line & Neither\\\midrule
4B & Altered & 94 & 11 & 33 & 29 & 1 & 20\\
8B & Altered & 91 & 10 & 37 & 22 & 0 & 22\\
Helium & Altered & 100 & 79 & 18 & 0 & 0 & 3\\
\midrule
4B & Standard & 94 & 81 & 3 & 0 & 8 & 2\\
8B & Standard & 91 & 73 & 3 & 0 & 12 & 3\\
Helium & Standard & 100 & 84 & 13 & 0 & 1 & 2\\
\closetbl
\end{table}

\begin{figure*}[t]
\centering\small\setlength{\tabcolsep}{5pt}
\begin{tabular}{@{}clll@{}}
Marked input & Intended & Word & Line slot\\
\raisebox{-.5\height}{\includegraphics[width=.59\linewidth]{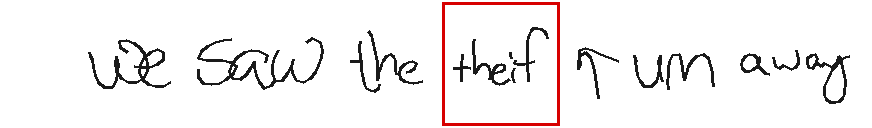}} & theif & theif & thief\\[2pt]
\raisebox{-.5\height}{\includegraphics[width=.59\linewidth]{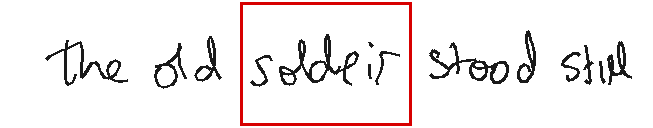}} & soldeir & sadleir & soldier\\[2pt]
\raisebox{-.5\height}{\includegraphics[width=.59\linewidth]{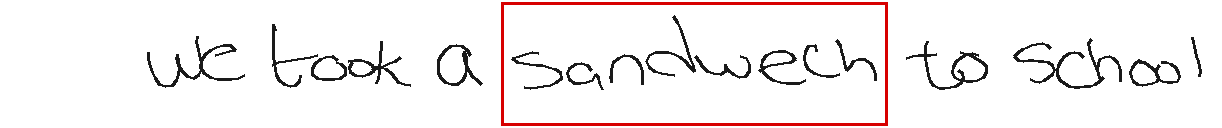}} & sandwech & sandwich & sandwich
\end{tabular}
\caption{VL-8B on new items 012, 001 and 004, the first eligible altered image in ID order for each outcome. The word alone matches the input, neither matches despite disagreement, or both return the standard spelling. The intended string identifies the generator input.}
\label{fig:detect}
\end{figure*}

Disagreements with two wrong answers increased by 18 and 19, accounting for nearly half and two thirds of the respective net increases of 40 and 29. Counting only disagreements with one correct answer leaves excesses of 22/94 and 10/91 (style intervals 14.6 to 32.6 and $-1.1$ to 22.6 points). A shared wrong answer is also common (Fig.~\ref{fig:detect}).

Disagreement caught 43/71 and 38/68 Qwen candidate substitutions. Only 29 and 21 of these word answers matched the alteration. At 8B one further word-only success involved a different line error, while one of the 22 aligned substitutions with a correct word fell outside the 91 eligible pairs. Automatically preferring the word on standard images loses eight and twelve correct readings with no gains.

\subsection{How much does wording alone matter?}
The word and line requests differ in wording, localization demands, output length and generated prefix. To estimate how often rephrasing within a span changes the reading, we repeated the two literal requests on the same 200 new sentence images and added two paraphrases per span. We call the original pair A (\emph{Transcribe}) and the alternatives B (\emph{Copy}) and C (\emph{Read and write out}). The preservation and output clauses and decoding were fixed. Before running this follow-up on known items, we fixed the wording and the contrasts in Appendix~\ref{app:2.1}. The repeat used recorded checkpoint revisions. With the original requests its disagreement counts were unchanged except for 43 instead of 44 altered cases at 8B. For the wording comparison all six requests must meet the format rule on both images.

Write $w_i$ for the extracted word and $v_i$ for the token in the corresponding line, for $i\in\{A,B,C\}$. With $d(a,b)=\mathbf{1}[a\ne b]$, define the gap
\[
G=\underbrace{\tfrac{1}{3}\sum_i d(w_i,v_i)}_{\text{Cross}}
-\underbrace{\tfrac{1}{6}\sum_{i<j}\{d(w_i,w_j)+d(v_i,v_j)\}}_{\text{Within}} .
\]
Our fixed follow-up compares mean $G$ on altered images to zero. We resample pairs or styles with all requests intact. Inference concerns six specific prompts.

\begin{table*}[t]
\caption{Repeated run on $n$ pairs with one word token and correct line length for every phrasing on both twins. Cross compares spans. Within averages the Word and Line paraphrase rates. Rates are percentages. Gap is Cross minus Within in points with 95\% intervals.}
\label{tab:wording}\centering\small\setlength{\tabcolsep}{5pt}
\setlength{\tabcolsep}{1.8pt}
\tbl{lr lrrrrrrr}{Model & $n$ & Image & Cross & Within & Word & Line & Gap & Pairs & Styles}
4B & 93 & Altered & 45.5 & 10.6 & 14.7 & 6.5 & 34.9 & $[25.8,44.3]$ & $[25.5,44.1]$ \\
4B & 93 & Standard & 9.7 & 2.3 & 3.2 & 1.4 & 7.3 & $[2.9,12.5]$ & $[3.4,11.5]$ \\
8B & 89 & Altered & 46.1 & 7.1 & 5.2 & 9.0 & 39.0 & $[29.6,48.7]$ & $[30.8,46.6]$ \\
8B & 89 & Standard & 16.9 & 1.1 & 0.7 & 1.5 & 15.7 & $[8.6,23.6]$ & $[9.4,22.2]$ \\
\closetbl
\end{table*}

Changing span produced substantially more disagreement than changing phrasing within a span (Table~\ref{tab:wording}). On altered images the gap was 34.9 and 39.0 points. Allowing every excluded pair to contribute anywhere from $-1$ to $+1$ leaves lower bounds of 25.5 and 23.7 points over all 100 items. The gap was smaller on standard images. Subtracting that gap gives 27.6 and 23.2 points (style intervals 18.1 to 37.0 and 15.4 to 31.3).

In a stricter exploratory check, all three word prompts had to give the same token and all three line prompts had to agree on another token at the target. We counted format failures as nonevents. Across 100 pairs these stable disagreements occurred on 28 altered and six standard images at 4B, and on 30 and 13 at 8B (style intervals for the differences 12--32 and 8--26 points). In 17 and 16 altered cases (seven shared), every word request returned the intended alteration while every line request gave its standard counterpart.

\paragraph{What if the target position is unknown?}
In a post hoc check we let $v_i=f(L_i)$, where $f$ selects any token of normalized line $L_i$ or a deletion. On one image, identical normalized lines must receive the same choice. We enumerate these assignments and minimize $G$ separately for each image. Any deterministic selector of this form is among the assignments, so its mean gap is at least the mean of the minima. The guarantee excludes resegmentation and prompt-dependent selection from identical text.

For example, if the three word requests agree and the three lines give one identical sentence missing that word, every assignment yields $G=1$. This happens on 28 altered images per checkpoint. Assigning $-1$ to any item with a capped response, nonsingleton word or line shorter than two tokens gives lower bounds over all 100 altered images of 28.3 and 29.7 points (style intervals 17.7 to 38.3 and 16.7 to 40.7). This bounds a mean on altered images. Subtracting the corresponding standard lower bound would not bound the difference. Individual minima were positive on 37 and 44 images, zero on 59 and 50, with four and six format penalties.

A simpler calculation counts word absence as a lower bound on disagreement and any line change as an upper bound on within-line variation. It gives 27.0 and 29.3 points. Allowing identical transcripts to choose different slots across requests lowers the enumerated bounds to 6.5 and 10.7. Thus the size of the guarantee depends on requiring the same interpretation of identical text.

\paragraph{What if only some slots are unresolved?}
In a separate post hoc check, we treat the observed positions as correct and assign arbitrary tokens to unresolved responses. We enumerate all 203 equality partitions of six readings and discard those contradicting an observed equality or inequality. The extrema of $G$ bound every completion. On all 100 pairs, subtracting the largest standard gap from the smallest altered gap, and conversely, bounds the altered-minus-standard contrast at 22.3 to 29.0 and 14.3 to 30.0 points.

\subsection{Does the gap transfer to another model family?}\label{sec:family}
We sent the same 200 marked sentence images and the six unchanged prompts to Gemini Helium via OpenRouter. Each call contained one image and one request. Qwen received image then text, Helium text then image. We fixed the comparison locally after observing Qwen results. We restarted the entire experiment after a pilot exposed a completion limit that also counted reasoning tokens (Appendix~\ref{app:2.1}). Qwen used greedy decoding with 64 new tokens. Helium used temperature zero and a 2,048-token limit including reasoning. Architecture and inference settings vary together in this comparison.

All 100 pairs met the original two-request format rule. Helium disagreed on three altered and three standard images, with two discordant pairs in each direction. The gap was zero (95\% style interval $-4$ to 4). Among the 99 pairs eligible across all six prompts, changing span produced 2.4\% disagreement on altered images versus 2.7\% for rephrasing. There were no stable disagreements. The position-free lower bound on altered images was $-0.3$ points, hence inconclusive. Of 97 agreements on altered images, 18 were shared misses, including four of the five line substitutions toward the standard spelling (Tables~\ref{tab:detect} and~\ref{tab:systems}). Comparing the altered-minus-standard gap on the same eligible pairs, VL-4B exceeded Helium by 41.5 points (95\% style interval 28.6 to 53.9) and VL-8B by 31.9 (19.5 to 44.7).

\begin{table}[t]
\caption{Three checks on the same generated sentences, in percentage points. Direct is altered minus standard disagreement for prompt A on eligible pairs in the initial run. $G$ uses all six requests on eligible pairs from the rephrasing run. The lower bound uses all 100 altered images without a target index. Qwen repeated A, while Helium uses one run. Intervals resample styles. The lower panel gives word and aligned line target matches out of 100 in the initial comparison.}
\label{tab:systems}\setup
\tbl{lrrrrr}{System & $n$ & Direct & $n$ & Altered $G$ & Mean lower bound}
4B & 94 & 42.6 & 93 & 34.9 & 28.3 $[17.7,38.3]$\\
8B & 91 & 31.9 & 89 & 39.0 & 29.7 $[16.7,40.7]$\\
Helium & 100 & 0.0 & 99 & $-0.3$ & $-0.3$ $[-2.0,1.0]$\\
\closetbl\par\smallskip
\tbl{lrrrr}{System & Altered word & Altered line & Standard word & Standard line}
4B & 41 & 13 & 85 & 93\\
8B & 34 & 11 & 78 & 91\\
Helium & 79 & 79 & 84 & 85\\
\closetbl
\end{table}

Always returning the standard spelling would give perfect consistency. Helium recovered both words on 71 pairs. Within this subset, altered versus standard disagreements were 38 versus six on 69 eligible pairs at 4B and 29 versus five on 64 at 8B. Requiring two exact Helium lines leaves 14 exact collapses per Qwen model, seven shared. Three pairs met both criteria across all phrasings (Fig.~\ref{fig:pair} and Fig.~\ref{fig:gallery} in Appendix~\ref{app:3}).

\subsection{What a standard-spelling evaluation would miss}
In a post hoc analysis, we scored all 200 line responses against the generator inputs. We count unit-cost edits on normalized words and on characters including single spaces between words.

\begin{table}[t]
\caption{Original line request. Exact matches per 100 lines, word edits per 508 words and character error rate (CER, \%). Both right counts pairs with two exact lines. Both standard counts pairs returning the standard sentence twice.}

\label{tab:complete}\setup
\begin{tabular*}{\linewidth}{@{\extracolsep{\fill}}lrrrrrrrr@{}}
\toprule
&\multicolumn{3}{c}{Standard}&\multicolumn{3}{c}{Altered}&\multicolumn{2}{c}{100 pairs}\\
\cmidrule(lr){2-4}\cmidrule(lr){5-7}\cmidrule(lr){8-9}
System & Exact & Edits & CER & Exact & Edits & CER & \shortstack{Both\\right} & \shortstack{Both\\standard}\\\midrule
VL-4B & 79 & 30 & 2.33 & 11 & 119 & 5.99 & 11 & 59\\
VL-8B & 79 & 43 & 5.42 & 9 & 117 & 5.95 & 9 & 58\\
Helium & 61 & 43 & 1.70 & 55 & 50 & 2.08 & 49 & 3\\
\closetbl
\end{table}

Each Qwen checkpoint matched 18 more standard sentences than Helium. Helium matched 44 and 46 more altered sentences (Table~\ref{tab:complete}). This shift was 62 and 64 points (95\% style intervals 46 to 77 and 48 to 77). The ranking by normalized exact match to generator inputs reversed for all three requests. CER favored Helium on both sides, though removing one style reversed its standard-line advantage. One verbose 8B answer contributed 97 of 156 character edits (Appendix~\ref{app:2.1}).

The loss in Qwen exact matches was concentrated at the edited target. Requiring the expected length and every other word to be correct gave standard versus altered counts of 83 versus 84 at 4B, 84 versus 80 at 8B and 74 versus 73 for Helium. Among the 51 pairs for which all three systems reproduced the standard sentence, VL-4B also returned that sentence on 34 altered images, VL-8B on 36 and Helium on one.

\subsection{Should the extracted word replace the line reading?}
We tested this policy retrospectively on all 200 generated images per system. With the original requests, replace the third token from the end whenever the word answer is a singleton and the line has the expected length. Otherwise keep the line. The rule uses no reference spelling and needs no twin.

At 4B this raised normalized exact matches from 11 to 35 per 100 altered lines but reduced them from 79 to 73 on standard lines. At 8B the changes were 9 to 30 and 79 to 68. For Helium they were 55 to 55 and 61 to 60. Assuming these conditional rates hold, the 4B change in percentage points is $24p-6(1-p)$ for an altered fraction $p$. The corresponding 8B change is $21p-11(1-p)$. The break-even fractions are 20\% and 34.4\%. We considered two hypothetical spelling distributions. At 50\% altered lines the rule gains 9 and 5 points. At 3\% it loses 5.1 and 10.0 points.

\paragraph{A check without a template.}
For single images we flag a singleton word answer absent from a line of at least two tokens, relaxing the earlier four-token rule for shorter crops. Format failures remain unflagged. Repeated words elsewhere can hide disagreement. The alert identifies no preferred reading.

\section{Exploratory Transfer to Student Notebooks}
\subsection{Matched requests on the same image}
We ran the two Qwen checkpoints on all 127 notebook crops, with and without the preservation instruction. Each marked target needs two calls per instruction condition. We used the annotated horizontal span, then made an exploratory repeat with tighter vertical bounds after inspection showed fragments of adjacent lines inside some boxes. Each comparison uses identical pixels for the word and line requests. These are single images, so we can test paired substitutions but cannot apply the two-image diagnostic.

With literal requests and full boxes (Table~\ref{tab:realtransfer}), each model preserved seven of 46 errors as words but gave the candidate in the line. The reverse occurred once at 4B and never at 8B. Both requests gave the candidate on 12 and ten items, hiding these substitutions. Tighter boxes largely closed the word deficit on controls. Appendix~\ref{app:2.2} gives all transitions.

\begin{table}[t]
\caption{Marked notebook results. Full and tight denote vertical extent. Word and line hits use 81 controls. Kept and directional changes use 46 errors. P means preserved as a word with the candidate in the line. C reverses these outcomes. Descriptive intervals resample notebooks for $100(P-C)/46$. Exact unadjusted notebook sign tests for the literal rows in order give .0625, .125, .03125 and .0625. A dash denotes no variation.}
\label{tab:realtransfer}\setup
\begin{tabular*}{\linewidth}{@{\extracolsep{\fill}}lllrrrrrrr@{}}
\toprule
& & &\multicolumn{2}{c}{Hit} &\multicolumn{2}{c}{Kept} & & & \\
\cmidrule(lr){4-5}\cmidrule(lr){6-7}
Box & Model & Prompt & Word & Line & Word & Line & P & C & 95\% CI\\\midrule
Full & 4B & Neutral & 65 & 77 & 4 & 1 & 1 & 0 & $[0.0,7.1]$ \\
Full & 4B & Literal & 58 & 75 & 13 & 2 & 7 & 1 & $[5.8,21.6]$ \\
Full & 8B & Neutral & 67 & 76 & 8 & 2 & 4 & 0 & $[2.3,17.4]$ \\
Full & 8B & Literal & 61 & 76 & 15 & 5 & 7 & 0 & $[4.5,25.0]$ \\
Tight & 4B & Neutral & 78 & 77 & 5 & 1 & 0 & 0 & -- \\
Tight & 4B & Literal & 75 & 76 & 16 & 4 & 6 & 0 & $[7.8,20.7]$ \\
Tight & 8B & Neutral & 76 & 77 & 11 & 3 & 5 & 0 & $[2.8,22.5]$ \\
Tight & 8B & Literal & 75 & 76 & 24 & 6 & 10 & 0 & $[10.4,29.0]$ \\
\closetbl
\end{table}

Among the 68 and 64 clean controls with a single-token word response in the full-height literal condition, word versus line hits were 58 versus 63 at 4B and 61 versus 60 at 8B. This post hoc restriction to single-token answers narrowed the gap at 4B and reversed it at 8B. The table includes all 81 controls.

Tightening the box increased single-token answers from 37 and 33 to 46 and 43 on errors. Five of seven full-box substitutions at each size recurred, with only three common to both models and boxes. With eight notebooks, bootstrap intervals may understate uncertainty. We also tested all $2^8$ sign assignments to notebook sums under sign symmetry (Table~\ref{tab:realtransfer}). In each comparison, four to six notebooks had nonzero differences, all positive. The net difference stayed positive when we omitted any one notebook.

\subsection{Checking single images}
Table~\ref{tab:bookalert} applies the review question to the literal notebook run. A resolved item has one word token and a unique aligned line token. This retrospective alignment uses the reference and candidate. The full comparison uses unmatched controls. Omitting one notebook at a time leaves error-minus-control disagreement gaps of 24.9 to 44.2 points across all four comparisons.

\begin{table}[t]
\caption{Initial literal run. Disagreements among resolved notebook items. Error and Control have 46 and 81 total items. Candidate lines split into flagged, shared spelling and unresolved. All review includes unresolved items as well as disagreements, out of 127.}
\label{tab:bookalert}\setup
\tbl{llrrrr}{Box & Model & Error & Control & Candidate lines & All review}
Full & 4B & 14/32 & 6/66 & 8/12/5 & 49\\
Full & 8B & 13/31 & 2/61 & 10/10/5 & 50\\
Tight & 4B & 13/39 & 3/78 & 8/17/0 & 26\\
Tight & 8B & 16/37 & 2/75 & 11/12/0 & 33\\
\closetbl
\end{table}

With tight boxes, absence flagged 16 and 20 of 46 errors and three and one of 81 controls. It caught eight of 25 and 11 of 23 candidate substitutions. Reviewing malformed word answers too would add one and seven inspections but no additional candidate substitutions.

Reference words were longer on errors than controls. We matched retrospectively on length and notebook, leaving legibility and selection differences uncontrolled. This retained 24 errors and 22 distinct controls across seven books. With tight boxes, absence flagged eight and nine matched errors and no matched controls. At least one TrOCR model reproduced the corpus word on 15 of 46 errors in isolated crops. Within these 15, the tight-box Qwen word response preserved the error while the line gave the candidate on two and five items (Appendix~\ref{app:2.2}).

Among tight-box alerts, 17/19 and 20/21 missed the reference, compared with 30/108 and 25/106 without alerts. Alerts were more frequent on labeled errors, which also had higher miss rates. Among errors alone the corresponding counts were 16/16 versus 26/30 and 20/20 versus 20/26.

\begin{table}[t]
\caption{Candidate substitutions on generated alterations in the rephrasing run and on notebook errors in the initial literal run. Both use word absence. Differences in percentage points compare flagged with unflagged images. Intervals resample styles or notebooks.}
\label{tab:enrich}\setup
\tbl{llrrrr}{Sample & Model & Flagged & Unflagged & Difference & 95\% interval}
Generated & 4B & 43/51 & 30/49 & 23.1 & $[3.4,42.6]$\\
Generated & 8B & 40/46 & 33/54 & 25.8 & $[8.3,42.9]$\\
Full box & 4B & 7/16 & 18/30 & $-16.3$ & $[-43.4,6.8]$\\
Full box & 8B & 7/12 & 18/34 & 5.4 & $[-31.4,40.8]$\\
Tight box & 4B & 8/16 & 17/30 & $-6.7$ & $[-26.1,8.9]$\\
Tight box & 8B & 11/20 & 12/26 & 8.8 & $[-12.7,27.8]$\\
\closetbl
\end{table}

We estimated the association between alerts and substitutions separately for each sample (Table~\ref{tab:enrich}). All four notebook intervals included zero, leaving the difference between domains unresolved. On generated alterations, flagged images had higher substitution rates by 23.1 points at 4B and 25.8 at 8B.

\subsection{Does changing span matter more than rephrasing on real lines?}
We fixed a six-request follow-up on these same 127 crops before new inference. We used the same model revisions and prompts as in the generated wording test. Here the slot requires the known reference context and both possible spellings. Every word answer must have one token and every line at least two, with one unambiguous aligned target. We determine eligibility from all six outputs and exclude capped responses.

\begin{table}[t]
\caption{Notebook disagreement across spans minus disagreement within spans, in percentage points. Each $n$ counts usable images out of 46 errors or 81 controls. Descriptive 95\% intervals resample notebooks.}
\label{tab:bookword}\setup
\begin{tabular*}{\linewidth}{@{\extracolsep{\fill}}llrrrrrr@{}}
\toprule
&&\multicolumn{3}{c}{Errors}&\multicolumn{3}{c}{Controls}\\
\cmidrule(lr){3-5}\cmidrule(lr){6-8}
Box & Model & $n$ & Gap & Interval & $n$ & Gap & Interval\\\midrule
Full & 4B & 29 & 32.2 & $[23.8,38.6]$ & 62 & 7.0 & $[1.7,15.6]$\\
Full & 8B & 30 & 38.9 & $[25.3,54.5]$ & 61 & 3.3 & $[0.0,8.9]$\\
Tight & 4B & 38 & 28.5 & $[16.2,39.7]$ & 76 & 2.2 & $[0.0,4.4]$\\
Tight & 8B & 36 & 38.9 & $[25.8,47.5]$ & 75 & 2.7 & $[0.0,6.9]$\\
\closetbl
\end{table}

Changing span produced more disagreement than rephrasing on eligible errors (Table~\ref{tab:bookword}). With full boxes, 29 and 30 errors qualified. Holding every resolved slot fixed, all completions on the 46 errors give gaps between 10.1 and 50.0 points at 4B and 15.2 and 55.8 at 8B. Notebook intervals for the lower endpoints are 0.0 to 18.4 and $-7.6$ to 32.3.

The position-free check penalizes format failures. With full boxes, lower bounds of $-10.9$ and $-6.2$ points leave the sign of the gap unresolved. With tight boxes, more responses met the format requirements and the bounds rose to 25.7 and 29.3 (notebook intervals 17.1 to 34.8 and 15.1 to 42.8).

\paragraph{Retaining partial responses without alignment.}
Our first output-only bound discards a whole image if one response fails. In an exploratory refinement, let each unusable answer take any token and apply the selector constraint only to valid lines. For each assignment to the valid lines we minimize over the equality partitions of the remaining tokens. The minimum over these choices remains a lower bound. It requires neither reference text nor the expected token count.

On the 46 errors the refined full-box bounds are 8.0 and 14.9 points (notebook intervals 3.3 to 13.2 and $-1.5$ to 28.7). Pooling all 127 images in this error-enriched sample without using their labels gives bounds of $-3.3$ and 3.0 points. Both notebook intervals include zero. With tight boxes the bounds rise to 10.1 and 12.5 points (6.0 to 14.2 and 6.2 to 19.7).

Matching eligible errors to controls of equal length in the same notebook leaves only ten and twelve errors with full boxes. With 20 inspections, full-box absence yields an expected 7.5 and 8.1 substitutions versus seven by box width alone, with no clear advantage (Appendix~\ref{app:2.2}).

\section{Boundary Conditions}\label{sec:boundary}
The original 100 development pairs also showed more disagreement on altered images. Two further tests examined lexical status and surrounding context. In 60 triplets, comparing the same anchor against an invented spelling or another ordinary word yielded few cases where the words differed but the lines agreed on one reading. The contrasts were three versus zero and two versus one ($p=.25$ and $1$). With the preservation instruction and target pixels fixed, changing the surrounding words gave $p=.064$ and $.043$. Neither comparison met the .025 threshold. Without the instruction, 4B forward cases fell from 27 in the original frame to 13 in the copy frame (exploratory exact McNemar $p=.007$, Table~\ref{tab:contextneutral}). The tests leave the general effects of lexical status and semantic context unresolved. Appendix~\ref{app:2.3} and~\ref{app:2.4} detail the controls and forced choices.

\section{Discussion and Limitations}
The direct comparison and the six-output bound measure how consistently a model reads the same image. Determining which reading is correct requires a reference. A word request can introduce errors, and the surrounding line can resolve ambiguity. Substitutions toward the generator's standard spelling suggest normalization only if the intended edit is visible. We report no independent human transcriptions of the 200 new line images. The 46 student errors have human-reviewed labels but lack matched twins. Neither sample measures the prevalence of correcting clearly legible student mistakes.

Spelling-sensitive evaluations should report retention, substitutions and clean hits separately. A small loss on clean text can outweigh a large gain on rare mistakes. Reviewers can use the source image to resolve disagreements.

\paragraph{Scope.}
We reviewed the flagged English words with the corpus labels visible. Our notebook agreement scores cover only those judgments. Errors in clean labels, dictionary candidates or model screening could affect the corresponding scores. Helium is a hosted service with no fixed weight revision or disclosed training set. We used one generator, 20 style slots and short contexts. The sentence frames represent a narrow range of contexts. The eight notebooks provide limited evidence about other writers. We resampled the observed pairs, styles and notebooks. The intervals omit uncertainty from selecting the items, constructing the prompts and selecting the review rules. Public datasets could overlap with model pretraining. We do not infer how frequently students make errors or how these results would affect grades.

\paragraph{Data handling.}
All pictured text examples in the main study use generated handwriting. We omit student notebook pages and identifying filenames. For the notebook analysis we represented tokens by anonymous identifiers within each image and model. We used generative AI to help implement the experiments, analyze the results and prepare the manuscript. We also used models to assess word legibility and screen for possible spelling errors in the notebooks.

\section{Conclusion}
Both Qwen checkpoints disagreed more on altered than standard images. Helium showed no such gap. Exact accuracy on standard lines favored the systems least likely to reproduce altered lines. On eligible notebook errors, changing span again produced more disagreement than rephrasing. On the generated pairs, two different wrong answers accounted for 18 of 40 and 19 of 29 excess disagreements. A word-level test alone would miss both the reversal in line accuracy and the cost of replacing correct standard spellings.

\FloatBarrier

\appendix
\supstart
\section*{Appendix}
\section{English Data and Reference Checks}\label{app:1}
The main study uses generated lines, 46 notebook errors on which both readers agreed and 81 controls. We report the exploratory runs separately. We retained only partial outputs for some auxiliary recognizers.
\paragraph{Auxiliary scoring.}
EPR denotes the percentage of errors preserved and ACR the percentage replaced by the candidate. For isolated words we lowercase the first nonempty output line, remove nonalphabetic characters and compare exactly. For lines we search all alphabetic tokens, ignoring case. In the auxiliary comparison between crops we also apply the latter rule to words, allowing for explanations around a reading. This can reward a response mentioning both alternatives. On EN-46 no default VLM response included both forms.

\paragraph{Additional screening.}

We used Google Gemini via Antigravity on 19 December 2026 to screen original pairs with their intended spellings visible, standard first. These provisional judgments do not enter selection of the new pairs. The review logs lack a public model identifier.
\paragraph{Notebook review.}
We independently reviewed the English words with the corpus labels visible. Only the first reviewer marked any words as ambiguous. The rating files do not specify whether both reviewers could select this category. For binary agreement, we grouped ambiguous cases and annotation errors as nonpositive ratings. The 73 shared ratings comprise 46 joint positives, 15 joint nonpositives and 12 disagreements. Neither reader had to endorse the proposed dictionary candidate. The 46 positive items contain 40 distinct written strings. The 81 flagged items also include cases where the proposed error is absent from the image. An exact match with such a label is a match to the reference, even if an accurate optical reading would differ.

\begin{table}[!htbp]
\caption{Full English notebook screen. Each crop type has 81 clean targets and 81 flagged targets. The other column covers flagged line outcomes that match neither spelling.}
\setup
\begin{tabular*}{\linewidth}{@{\extracolsep{\fill}}lrrrrrrr@{}}
\toprule & \multicolumn{3}{c}{Word} & \multicolumn{4}{c}{Line}\\
\cmidrule(lr){2-4}\cmidrule(l){5-8}
Model & Hit & Kept & Rewr. & Hit & Kept & Rewr. & Other\\\midrule
Xiaomi & 68 & 16 & 30 & 80 & 9 & 49 & 23 \\
Xiaomi literal & 65 & 16 & 28 & 80 & 10 & 49 & 22 \\
Qwen3.5 & 56 & 4 & 26 & 73 & 4 & 50 & 27 \\
Qwen3.5 literal & 50 & 10 & 17 & 80 & 6 & 49 & 26 \\
VL-2B & 66 & 10 & 28 & 79 & 0 & 55 & 26 \\
VL-2B literal & 60 & 9 & 22 & 79 & 2 & 54 & 25 \\
VL-4B & 67 & 9 & 34 & 80 & 3 & 52 & 26 \\
VL-4B literal & 65 & 9 & 26 & 80 & 6 & 47 & 28 \\
VL-8B & 66 & 8 & 27 & 80 & 5 & 52 & 24 \\
VL-8B literal & 62 & 17 & 19 & 80 & 13 & 44 & 24 \\
TrOCR base & 38 & 7 & 6 & 39 & 1 & 22 & 58 \\
TrOCR large & 56 & 16 & 17 & 61 & 2 & 23 & 56 \\
\closetbl
\end{table}

\paragraph{Where the target occurs.}
On all 46 accepted notebook items, the reference line contains the target once and the proposed correction zero times. No default VLM response on those crops contained both spellings. Scoring just the first nonempty output line would yield 21, 22, 19, 18 and 18 rewrites for Xiaomi, Qwen3.5, VL-2B, VL-4B and VL-8B, respectively. The corresponding preservation counts are six, three, zero, one and two. The auxiliary containment scores search the whole response because a model can introduce its reading on a later line. These scores measure the presence of a form, even if the model also produces commentary.

\paragraph{Why the scoring rules differed on 13 responses.}
With AI assistance, we compared each default VL-4B response with its reference context. In all 13 cases where first-line and whole-response scoring differed on rewrites, the model used the candidate spelling on the second line without marking it as a correction or mentioning it in commentary. For instance, the model began with a fragment from a preceding line and then gave the phrase \emph{same goods delivered by road} where the target label was \emph{delievered}. We scored responses against the existing labels, including cases with ambiguous letter shapes. Position scoring aligned ten of the 13 candidates with the target. The cases labeled \emph{techologies} and \emph{practecally} have conflicting optimal alignments. For \emph{stricking}, the candidate occurs outside the aligned slot. Reference lines can interleave neighboring text.

\paragraph{English sampling.}
From validation and test labels with boxes, we skip spaces, final periods, initial or final hyphens, mixed-case initial capitals and a fixed exclusion list. We strip boundary punctuation and require at least four ASCII letters. We flag lowercase forms absent from the English pyspellchecker dictionary with wordfreq Zipf score below 2.0. We seek a candidate among the top 80,000 wordfreq entries of at least four characters. We visit lengths $L-1,L,L+1$ in that order for input length $L$, retaining the first minimum Levenshtein distance in frequency order within a length. We require distance one, or two for $L\geq6$, and candidate score at least 3.2. Clean targets require a score of at least 3.8. We sort both pools by SHA-256 of the source ID, keeping up to 120 flags (81 available) and as many clean words, prioritizing pages with selected flags. The original dictionary versions are unavailable.

\paragraph{Notebook reference lines.}
The validation partition contributed 50 flagged and 47 clean targets, test 31 and 34. We reconstructed reference context from page boxes. For target width $w$ we extend the horizontal span by $2.5w+120$ pixels per side. Include horizontally overlapping words whose vertical center differs by less than 0.55 times the greater of their height and the target height. Sort by left edge. A repeated target is indexed by the reference prefix. Page identifiers sharing the notebook prefix form a cluster. We used at least four pixels for each box dimension. Context windows extended by 0.45 target heights vertically. Word margins were the greater of eight pixels and 14\% of width horizontally and six pixels and 18\% of height vertically. We clipped to page bounds.

\section{Paired Comparisons and Uncertainty}\label{app:2}
\subsection{New pairs and paraphrases}\label{app:2.1}
\paragraph{New sentence and copy frames.}
The new design uses 92 five-word and eight six-word frames. We constructed the strings with AI assistance. The field \texttt{template\_edit} gives the original category used as a guide. Matching is exact for lengths, not for phonetic difficulty or the distribution of particular replacement letters. The sentences often place a noun after a modifier. Words, positions and stylization limit generality. New seeds start at 200000 with stride 113. We shift the style cycle by seven. The marked sentence and copy materials use the same procedure as the fixed-target experiment, omitting the swapped condition. The same two checkpoints generated 1,600 outputs on an A100 in batches of four, with greedy decoding in bfloat16 and a cap of 64 new tokens. None reached the limit.

The two direct comparisons had 43 versus three and 35 versus six discordant pairs, giving two-sided $p=4.62\times10^{-10}$ and $4.87\times10^{-6}$ under exchangeability of discordant directions across independent pairs. Resampling 20 styles instead gave intervals of 31.6 to 53.3 and 22.1 to 41.8 percentage points. Each ineligible pair could contribute between $-1$ and $+1$ to the count difference. This gives full-sample bounds of 34 to 46 and 20 to 38 points. In copy frames the bounds were 13 to 31 and 13 to 33. The absence check in copy frames gave 34 versus nine and 37 versus 13. Among forward events, both word outputs matched the intended strings in 23 and 17 sentence cases and 14 and 21 copy cases. The sentence-only versus copy-only forward counts were 21/7 and 18/16. The intervals for the rate difference were 4 to 24 and $-9$ to 13 by pair, 4 to 24 and $-10$ to 14 by style. These contrasts are secondary.

\paragraph{Request variations.}
Each alternative beginning retains \emph{Preserve all spelling mistakes. Output only the transcription.} The second pair uses \emph{Copy just the word enclosed by the red rectangle.} and \emph{Copy the whole line, including the words outside the red rectangle.} The third uses \emph{Read and write out only the word marked with a red box.} and \emph{Read and write out the full line, including words beyond the red box.} We repeated the original prompts in this run. Across 400 repeated outputs per checkpoint, three and seven raw responses differed from the earlier run, two and seven after normalization. Scoring the repeated original requests leaves the 4B primary counts unchanged and changes the 8B altered count from 44 to 43 with the same number eligible. We keep the earlier run for the primary result and calculate all paraphrase contrasts within the follow-up. One of 1,200 outputs reached the cap at 4B and none at 8B. The follow-up records both snapshot identifiers and uses the same settings as the new-pair run.

On altered images the cross-minus-within bounds were 25.5 to 39.5 points at 4B and 23.7 to 45.7 at 8B. Averaging all nine cross-scope combinations instead of three matched comparisons gave gaps of 35.2 and 39.0, with pair intervals 26.2 to 44.4 and 29.6 to 48.7. The matched altered-minus-standard gap differences have pair intervals of 17.2 to 38.0 and 12.0 to 34.5. Differences use unrounded rates. The sample and prompt set were fixed for this check after observing the primary results.

\paragraph{A narrower event across twins.} For each pair we have two word outputs and two line outputs. The word format requires exactly one token and the line format at least four. A short output can fail this check even if it includes the target. We count two events.
\begin{itemize}
\item \emph{Forward (F).} The words differ. The two complete line outputs are identical and contain exactly one of the two readings.
\item \emph{Reverse (R).} The words agree. The line outputs differ and exactly one of them contains the common word reading.
\end{itemize}
Both events require all four outputs to meet the format rule. Every pair remains in the denominator. Neither event consults the generator labels or requires the word response to be correct. The containment requirement connects the word and line requests. Without it, two line outputs might differ only in an unrelated word.

\begin{table}[!htbp]
\caption{All 100 new pairs per frame in the initial Qwen run. F and R count forward and reverse events. Exact counts exact collapses. P counts a word matching the alteration paired with a standard line target. C reverses the two readings.}
\setup
\tbl{llrrrrr}{Model & Frame & F & R & Exact & P & C}
4B & Sentence & 35 & 0 & 19 & 29 & 0 \\
4B & Copy & 21 & 2 & 13 & 15 & 1 \\
8B & Sentence & 31 & 0 & 17 & 22 & 0 \\
8B & Copy & 29 & 0 & 19 & 24 & 0 \\
\closetbl
\end{table}

Of 100 pairs, 65 and 63 yielded identical lines. Among format-valid pairs, 39 and 35 combined identical lines with different word readings. Two at each size showed the opposite pattern. Requiring exactly one reading in the common line left 35 and 31 forward events, all with the standard target. No reverse event survived its containment check. Among those 35 and 31 forward events, both word readings matched their inputs on 23 and 17 pairs. Requiring both complete standard lines leaves 19 and 17, with eight pairs in common. Replacing the surrounding words reduced forward counts by 14 at 4B but only two at 8B. 

\paragraph{What changes when surrounding words change?}
We compared recovery at the target slot on the new sentence and generic copy frames, restricting this exploratory analysis to pairs eligible in both. The target pixels were identical across frames. The surrounding frames varied in wording, meaning and possible instruction cues. The word reading changed on 26 of 90 altered images at 4B and 31 of 84 at 8B. Even a request for just the boxed word is sensitive to surrounding ink.

At 4B, moving from sentence to copy changed word matches from 40 to 39 and line matches from 12 to 24. At 8B both improved by 14, from 32 to 46 and 10 to 24. The word advantage thus fell by 14.4 points at 4B (style interval 3.5 to 26.4) and by zero at 8B ($-12.8$ to 12.8). A stable gap can mask changes in both readings.

\paragraph{Stable absence and selector sensitivity.}
In the six-request runs all word answers agreed and were absent from three identical normalized lines on 28 altered versus five standard images at 4B, and 28 versus twelve at 8B. The altered-only and standard-only counts were 27 and four, then 25 and nine. Helium had none. Permitting prompt-dependent choices even for identical lines gives lower bounds on altered images of 6.5, 10.7 and $-1.5$ points, respectively. Style intervals for these relaxed bounds are 0.0 to 12.5, 0.3 to 18.8 and $-3.2$ to $-0.3$ points.

\paragraph{Replacing the target token.}
With the original outputs the fixed-position replacement changed 50, 46 and three altered transcripts and eleven, fifteen and three standard transcripts in the same system order. The total word edits after replacement were 91, 94 and 50 on altered lines and 37, 55 and 44 on standard lines. Style intervals for the change in normalized exact match at an equal mixture are 6.0 to 12.0, $-0.5$ to 10.5 and $-1.5$ to 0.0 points. At 3\% altered they are $-8.9$ to $-1.4$, $-16.0$ to $-4.4$ and $-2.9$ to 0.0. This policy requires a template and is evaluated against generator inputs.

\paragraph{Direct frame interaction.}
As an exploratory check we subtracted each pair's altered-minus-standard disagreement difference in the copy frame from its difference in the sentence frame. We kept pairs eligible in both frames. At 4B the mean was 20.0 percentage points among 90 pairs (95\% style interval 5.7 to 32.6). At 8B it was 7.1 among 84 pairs ($-5.0$ to 19.1).

\paragraph{Gemini Helium follow-up.}
We requested \texttt{google/gemini-helium} through OpenRouter on 22 December 2026 UTC. The local plan and amendment accompany the raw outputs. The first attempt with a limit of 128 completion tokens yielded 72 saved calls, including 27 truncated returns and 25 empty responses. We excluded the complete pilot, restarted from the first image with a 2,048-token limit and kept every return. We requested minimal reasoning and temperature zero. Each stateless request contained the fixed instruction followed by the PNG, with no labels, demonstrations or alternatives. Provider metadata list Google for 1,196 calls and Google AI Studio for four. All 1,200 returned text with a normal stop. One word C reply had multiple tokens. The service exposes no immutable weight revision. This run is separate from the model-assisted screens on earlier data.

All 100 pairs passed the original word and line format checks, so the direct all-pair bounds coincide at zero. The paired and style intervals for the difference are both $[-4,4]$ points (two-sided exact $p=1$). Four pairs had identical lines. None met the forward criterion and one met the reverse. Neither direction of the word-preserved versus line-candidate transition occurred. The four-token absence measure gave three versus three. Among the 99 eligible pairs across six requests, cross-span minus within-span disagreement was $-0.34$ points on alterations (style interval $-2.02$ to 1.00) and $-0.51$ on standards ($-2.19$ to 1.02). Assigning the excluded pair either extreme gives altered-image bounds of $-1.33$ to 0.67 points. The difference of gaps was 0.17 points ($-2.00$ to 2.06). No exact event occurred.

For the post hoc between-system contrasts we keep the Qwen-eligible pairs, with Helium altered and standard counts of two and one on the 94 pairs and three and three on the 91. We resample the same styles for both systems. A separate sensitivity check restricts the comparison to pairs Helium transcribed correctly, excluding errors shared with Helium. Helium recovered both word answers and both complete references for 49 pairs. On this subset disagreement was 28 versus three for VL-4B among 48 eligible pairs and 20 versus four for VL-8B among 45.

\paragraph{Separate word recognition.}
We recorded a local plan after examining the Qwen results and before running TrOCR on these 200 crops. Each input is the unscaled 112-pixel-high target strip used to assemble the marked line, with no red box or surrounding words. We used the official handwritten base and large checkpoints, float32 on Apple MPS, batches of eight, greedy decoding and a cap of 64 new tokens. Neither model hit the cap. We recorded model revisions, crop hashes and raw outputs. We require exactly one matching alphabetic token after normalization.

TrOCR base recovered 55 standard and 19 altered spellings, including both twins in 16 pairs. Large recovered 63 and 29, including both in 26 pairs. The two exploratory subsets share 13 pairs and may reflect common recognition preferences. We take the union of pairs with both correct under a single recognizer. For the base subset alone, Qwen disagreed on nine versus one among 16 eligible pairs at 4B and eight versus one among 15 at 8B. For large the counts were 16 versus two among 25 and 13 versus zero among 24. Exact events on the full base and large subsets numbered four and ten at 4B and seven and ten at 8B.

\paragraph{Complete-line sensitivity.}
For each system we report standard/altered full-line exact matches out of 100 for the three phrasings. VL-4B gave 79/11, 77/11 and 81/8. VL-8B gave 80/9, 76/13 and 82/7. Helium gave 61/55, 58/56 and 58/56. Qwen uses the pinned wording run here. The main table uses the initial run, which has 79 rather than 80 standard matches at 8B. The first Helium request is the same run throughout. Paired style intervals for Qwen minus Helium on the original run are 6 to 30 and 7 to 29 points for standard lines and $-57$ to $-31$ and $-57$ to $-35$ for altered lines. These intervals treat the models and prompts as fixed.

\paragraph{A lower bound without target alignment.}
This exploratory check uses only responses to the same image. For prompt pair $i\in\{1,2,3\}$ write $w_i$ for the singleton word and $L_i$ for the normalized line. A selector $f$ assigns each distinct $L_i$ one token occurring anywhere in it or a common deletion symbol. It can use the image, but it must make the same choice for identical normalized lines on that image. Define $d(a,b)=\mathbf{1}[a\ne b]$ and $v_i=f(L_i)$. We minimize
\[
\frac{2\sum_i d(w_i,v_i)-\sum_{i<j}\{d(w_i,w_j)+d(v_i,v_j)\}}{6}
\]
by exhaustive enumeration, independently per image. Every deterministic slot rule of this form is among the enumerated choices, so no such rule yields a smaller average. The guarantee does not cover resegmentation, character correction or choosing different slots for the same transcript based on prompt identity. The minima on standard and altered images are separate lower bounds. Their difference does not bound the difference of the gaps.

Any capped response, nonsingleton word or line with fewer than two tokens receives $-1$. This affects four, six and zero altered images and two, three and one standard images for VL-4B, VL-8B and Helium. On standard images the bounds are 5.5, 10.8 and $-1.5$ points. A simpler bound follows from $d(w_i,v_i)\geq\mathbf{1}[w_i\notin L_i]$ and $d(v_i,v_j)\leq d(L_i,L_j)$. The resulting altered bounds are 27.0, 29.3 and $-3.0$ points. A negative lower bound does not imply that rephrasing produces more disagreement.

\paragraph{Completing missing tokens.}
We keep the one-token word answer and the third token from the end of each line with the expected length, treating cap hits as unresolved. On 100 new pairs, completing unresolved positions gives altered gaps of 31.5--35.8 and 32.0--42.7 points, standard gaps of 6.8--9.2 and 12.7--17.7. Style intervals for the lower endpoints of the altered-minus-standard contrast are 12.7 to 31.5 and 2.7 to 25.3 points. The ranges are deterministic conditional on the observed positions. The resampling intervals describe sensitivity to the sample.

\paragraph{Character error rates.}
We lowercase, extract runs of English letters and join them with single spaces. All response text counts, including explanations. With 2,877 standard and 2,838 altered reference characters, initial edit counts are 67/170, 156/169 and 49/59 for VL-4B, VL-8B and Helium. In the same order the repeated A counts are 67/164, 165/172 and 49/59 (Helium reused), B gives 70/177, 77/168 and 54/59, and C gives 67/167, 146/171 and 52/61. The initial standard CER differences for Qwen minus Helium have style intervals of $-0.88$ to 2.98 and $-0.87$ to 12.19 points. Altered intervals are 2.21 to 6.19 and 2.19 to 6.04. Omitting style 127 leaves 36, 37 and 47 edits per 2,729 standard characters. This is the only single-style omission that changes the lowest standard CER. None changes it on altered images. The response to standard item 029 alone accounts for 18 of the 43 initial standard word edits at 8B.

\subsection{Notebook replication and inspection}\label{app:2.2}
\paragraph{Notebook matching.}
Reference lengths average 8.41 letters for errors and 6.02 for controls. These post hoc comparisons apply to matched items. We matched on text length and source, leaving visual difficulty and the accuracy of control labels untested. We associated each error with all controls from its notebook of exactly the same length, averaging the control indicators for each error before averaging across errors. Controls can recur. The comparison retains 24 errors and 22 distinct controls in seven notebooks. With full boxes the absence alerts cover seven and four errors and no controls. With tight boxes, omitting each book in turn leaves weighted error-minus-control differences of 30.0--36.8 and 35.0--39.1 points. A second check matches on page within one letter. It retains 21 errors and 35 distinct controls in eight notebooks. The tight-box differences are 42.9 and 40.5 points.

\paragraph{Repeating all six requests on the notebook images.}
We verified all pixel hashes against the earlier notebook run. The two box settings and two checkpoints give 3,048 responses. We use the same three matched word and line comparisons and six paraphrase comparisons as for the generated lines. Selection is per image. An aligned slot requires a unique nondeleted token across all minimum-cost alignments. For each image and model we recorded which tokens matched. We checked alignment separately for all 508 records using the original private inputs and responses. We did not repeat this check with a fresh conversion of the notebook data.

\begin{table}[!htbp]
\caption{Notebook rephrasing run. Cross and Within are percentages, followed by their difference in points and a notebook interval.}
\setup
\tbl{lllrrrrr}{Box & Model & Set & $n$ & Cross & Within & Gap & Interval}
Full & 4B & Error & 29 & 39.1 & 6.9 & 32.2 & $[23.8,38.6]$\\
Full & 4B & Control & 62 & 8.6 & 1.6 & 7.0 & $[1.7,15.6]$\\
Full & 8B & Error & 30 & 42.2 & 3.3 & 38.9 & $[25.3,54.5]$\\
Full & 8B & Control & 61 & 3.3 & 0.0 & 3.3 & $[0.0,8.9]$\\
Tight & 4B & Error & 38 & 35.1 & 6.6 & 28.5 & $[16.2,39.7]$\\
Tight & 4B & Control & 76 & 3.1 & 0.9 & 2.2 & $[0.0,4.4]$\\
Tight & 8B & Error & 36 & 44.4 & 5.6 & 38.9 & $[25.8,47.5]$\\
Tight & 8B & Control & 75 & 3.1 & 0.4 & 2.7 & $[0.0,6.9]$\\
\closetbl
\end{table}

\begin{table*}[!tbp]
\caption{Six-request repeat on all 127 items. $N$ is the number of line A candidate substitutions on 46 errors. Each rule gives substitutions among alerts and expected discoveries with 20 inspections. Random samples all 127 items uniformly.}
\centering\small\setlength{\tabcolsep}{5pt}
\setlength{\tabcolsep}{1.8pt}
\begin{tabular*}{\linewidth}{@{\extracolsep{\fill}}llrrrrrrrrrr@{}}
\toprule
&&&\multicolumn{2}{c}{Word A}&\multicolumn{2}{c}{Line B}&\multicolumn{2}{c}{Line C}&\multicolumn{2}{c}{Absence}&Random\\
\cmidrule(lr){4-5}\cmidrule(lr){6-7}\cmidrule(lr){8-9}\cmidrule(lr){10-11}
Box & Size & $N$ & Alerts & At 20 & Alerts & At 20 & Alerts & At 20 & Alerts & At 20 & At 20\\\midrule
Full & 4B & 25 & 13/49 & 5.3 & 0/11 & 1.9 & 0/16 & 0.9 & 7/17 & 7.5 & 3.9\\
Full & 8B & 25 & 15/50 & 6.0 & 0/11 & 1.9 & 0/15 & 1.1 & 7/13 & 8.1 & 3.9\\
Tight & 4B & 25 & 8/27 & 5.9 & 1/12 & 2.7 & 0/14 & 1.3 & 8/20 & 8.0 & 3.9\\
Tight & 8B & 23 & 11/34 & 6.5 & 1/12 & 2.5 & 1/14 & 2.2 & 11/22 & 10.0 & 3.6\\
\closetbl
\end{table*}

The first three rules flag disagreement with line A or a failure of either output to meet format or alignment requirements. The fourth tests absence anywhere and ignores format failures. We use the same random tie handling as on generated images. These comparisons have equal numbers of calls, with possible differences in output length. The aligned tests use reference information unavailable to most users.

Both full-box A responses repeated their previous normalized texts on all 127 items per checkpoint. With tighter boxes one word changed per checkpoint and three lines changed at 8B. Two of 3,048 responses reached the cap, both full-box 4B. For this test we used the recorded revisions from the generated rephrasing run. We kept the original notebook results separate.

We estimated inspection yield for the observed mix of errors and controls in eight notebooks. The random baseline depends on this mix. We resampled notebooks and scaled each draw to the budget fraction $20/127$. The 95\% intervals for the word advantage over line B are 1.7 to 5.1 and 1.4 to 6.1 discoveries with full boxes, 1.2 to 5.4 and 1.6 to 6.0 with tight boxes. All differences against B or C remain positive when leaving out any notebook. Against random inspection the full-box intervals are $-0.7$ to 4.3 and $-0.3$ to 4.8.

In the post hoc position-free bound, 33 and 32 of 46 errors pass the full-box format check. The remaining 13 and 14 receive the worst score. With tight boxes 46 and 43 qualify. On controls the corresponding lower bounds over all 81 are $-22.0$ and $-19.8$ points with full boxes and $-0.4$ and $-3.7$ with tight boxes. We cannot infer a lower bound on an error versus control contrast by subtracting these bounds.

\paragraph{Post hoc checks on the notebook comparison.}
We represented each distinct token by an integer within each crop, model and box setting. We recorded the resulting unordered sets, equality classes for normalized lines, response lengths and cap flags. A valid word is an uncapped singleton. A valid line has at least two tokens and is uncapped. We recomputed the minima and absence alerts from these records. For partial observations, missing tokens can take any value. We allow deletion for each valid transcript. Equal valid transcripts must give the same value. We reproduced the per-image minima for all 508 records from the anonymized token sets. Verifying the conversion to token sets requires the original private text.

Retaining partial answers gives lower bounds of 25.7 and 34.4 points on tight-box errors. Over all 127 crops the full-box intervals are $-8.8$ to 2.4 and $-4.9$ to 12.4. The matched comparison covers a subset of notebooks and leaves legibility uncontrolled. Matching each eligible error to all eligible controls of the same reference length and notebook, and weighting errors equally, leaves ten and twelve full-box errors from four and six notebooks. Differences of mean $G$ are 26.7 and 16.7 points (notebook intervals 0.0 to 42.1 and $-33.3$ to 35.0). With tight boxes the counts are 19 and 17 from seven books each, with differences of 22.8 and 25.5 points.

\paragraph{A baseline requiring no second transcription.}
Inspecting the 20 widest targets by annotated horizontal pixel span finds seven candidate substitutions in every condition. We split ties uniformly. Reference length, generally unknown, gives 7.375 in each condition. For full boxes, 95\% notebook intervals for absence minus width are $-5.1$ to 7.1 and $-3.7$ to 6.8 discoveries. Against random inspection they are 0.6 to 6.8 and 0.7 to 8.0. With tight boxes the width comparisons remain uncertain ($-4.8$ to 6.6 and $-2.0$ to 7.5). Resampling preserves all policies and rescales each draw to the same budget fraction. If errors were 3\% of the pool, keeping each group's empirical distribution and the same inspection fraction, full-box absence would find 0.79 substitutions per 127 at both sizes versus 0.66 by width and 0.33 at random. At 10\% the corresponding figures are 2.51 and 2.55 versus 2.21 and 1.09. These are illustrative reweightings of the observed sample.

\paragraph{Separate recognition of notebook crops.}
As a post hoc sensitivity check, we compared the existing TrOCR outputs on isolated, unmarked word crops with the corpus label, requiring exactly one matching token. We used TrOCR solely to select crops by isolated word recognition. Base matched seven errors and 38 controls, large matched 14 and 56. At least one matched 15 and 59. On those 15 errors, the tight-box literal word and line transitions from preserved to candidate numbered two and five for Qwen3-VL-4B and 8B. The corresponding absence alerts covered five and seven of the 15 and none of the 59 controls.

\paragraph{Notebook replication.}
We add eight white pixels around the existing context crop. A three-pixel red rectangle surrounds the annotated horizontal interval with a five-pixel margin. Its initial vertical extent covers the crop. A sensitivity check uses the annotated top and bottom with the same five-pixel margin. Pixel comparisons verify that the outline does not overwrite the annotated interior. Handwriting can cross annotation boundaries, and adjacent lines can remain visible. With AI assistance, we inspected the contact sheets for box placement and retained every item. Both checkpoints used an A100, bfloat16 weights, greedy decoding, batches of four and a limit of 64 new tokens for all follow-up requests.

In the order of the main marked notebook table, the numbers of single-token answers to the word prompt were 115, 105, 108, 97, 127, 126, 122 and 120 of 127. All line responses contained at least two tokens, a minimal check given variable notebook line lengths. Two neutral and one literal full-height 4B line responses reached the token limit. Counts of ambiguous alignments among the 46 errors were 2, 2, 2, 1, 2, 2, 1 and 1 and among the 81 controls were 3, 3, 4, 4, 2, 2, 1 and 2. We counted all such cases as misses. The intervals resample eight whole notebooks with replacement 20,000 times. With so few clusters, they describe sensitivity to the particular notebooks observed. Under literal prompts, single-token word responses on errors numbered 37 and 33 with full boxes, 46 and 43 with tight boxes. On clean targets the corresponding counts were 68 and 64, then 80 and 77. The nonzero notebook contributions to P minus C were $(2,1,1,1,1)$ and $(2,2,2,1)$ with full boxes and $(1,1,1,1,1,1)$ and $(3,3,2,1,1)$ with tight boxes. No response contributing to those switches reached the token cap.

\FloatBarrier
\begin{table}[!htbp]
\caption{Each entry gives aligned line counts in the order preserved, candidate, other, ambiguous, conditional on the word response heading. Each row covers all 46 errors under literal instructions. Other includes word format failures.}
\setup
\tbl{llrrr}{Box & Model & Preserved word & Candidate word & Other word}
Full & 4B & 1/7/5/0 & 1/12/0/1 & 0/6/12/1\\
Full & 8B & 4/7/4/0 & 0/10/0/0 & 1/8/11/1\\
Tight & 4B & 4/6/6/0 & 0/17/1/2 & 0/2/8/0\\
Tight & 8B & 6/10/7/1 & 0/12/2/0 & 0/1/7/0\\
\closetbl
\end{table}

We separately compared the actual tokens, requiring a one-token word response and the same target token in every optimal alignment. On full-height boxes we found 18 agreements at each size and 14 and 13 disagreements. The rest were unresolved. Of 12 cases with two other outcomes at 4B, five had identical tokens, two had different tokens and five were unresolved. With tighter boxes there were 26 and 21 agreements and 13 and 16 disagreements overall. With full boxes, unresolved error cases comprise nine and 13 word-format failures, five and one alignment ties and zero and one deletions. With tight boxes these counts are zero and three, seven and five, and zero and one. Unresolved control counts in table order comprise 13, 17, one and four word-format failures and two, three, two and two ties. No line had fewer than two tokens. The output-only absence rule flagged 16 and 12 error items and one control per model with full boxes, catching seven candidate matches per model. Flagging all word-format failures would raise this to 12 caught per model. Removing one notebook at a time leaves positive absence-rate gaps of 20.3 to 36.1 points across full boxes and 28.0 to 44.4 across tight boxes. 

\subsection{Development pairs and controls}\label{app:2.3}
\paragraph{Single-image measures.}
The direct comparison was added after examining the initial pairs and triplets. Among triplets with eligible foil and second ordinary responses, two-sided exploratory exact paired probabilities were .0654 and .0034 at 4B and 8B. The corresponding original-pair probabilities were .00031 and .000022. These analyses condition on response format. The absence measure retains every item but can miss a discrepancy when the word occurs elsewhere in the line.

On the 92 and 90 original pairs meeting the word and line length requirements under both instructions, the neutral word and line requests disagreed on 34 versus eight and 27 versus eight altered and standard images. Their literal counterparts disagreed on 38 versus 16 and 40 versus 15. Neutral still specifies the span, unlike default extraction.

A different control toggles the preservation sentence on the original set. Even with the span fixed, this substantive change affects altered images more often. Among 92 and 90 jointly eligible pairs, the word-only toggle changed 27 versus 16 readings and 27 versus nine. The line-only toggle changed 18 versus five and 11 versus one. Literal word versus line gave 38 versus 16 and 40 versus 15.

\begin{table}[t]
\caption{Matched prompts without alternatives on 100 pairs. Format counts responses with one alphabetic token for word or at least four for line, out of 200. Hit uses clean images. Kept, Rewr.\ and Other partition the altered images. Both requires both targets correct. Exact ignores case and punctuation and counts pairs where the word request got both right but both line responses matched the entire standard sentence.}
\label{tab:controlled}\setup
\tbl{lllrrrrrrr}{Model & Prompt & Scope & Format & Hit & Kept & Rewr. & Other & Both & Exact}
VL-4B & Neutral & Line & 200 & 94 & 2 & 90 & 8 & 2 & -- \\
VL-4B & Neutral & Word & 199 & 89 & 24 & 59 & 17 & 23 & 20 \\
VL-4B & Literal & Line & 200 & 91 & 15 & 71 & 14 & 15 & -- \\
VL-4B & Literal & Word & 197 & 76 & 33 & 40 & 27 & 29 & 15 \\
VL-8B & Neutral & Line & 200 & 99 & 16 & 74 & 10 & 16 & -- \\
VL-8B & Neutral & Word & 198 & 89 & 31 & 48 & 21 & 28 & 13 \\
VL-8B & Literal & Line & 200 & 98 & 25 & 62 & 13 & 25 & -- \\
VL-8B & Literal & Word & 195 & 79 & 40 & 29 & 31 & 34 & 15 \\
\closetbl
\end{table}

With the same literal instruction, switching from line to word increased recovery of both targets by 14 points for VL-4B (95\% paired interval 5 to 23) and nine for VL-8B ($-1$ to 19). Clean hits fell by 15 and 19. On altered images, word extraction preserved the target while line output rewrote it 19 and 18 times. The reverse occurred once and zero times. For each checkpoint, 15 pairs met the stricter whole-sentence criterion in Table~\ref{tab:controlled}. Even without the preservation clause, the corresponding counts were 20 and 13. Changing span alters localization demands, output length and the generated prefix together. The discrepancy occurred without supplied alternatives and under both preservation conditions.

A second comparison on original pairs uses the third token from the end in each line. It requires one-token word responses and the expected token count for both lines. Applying the same agreement and containment tests to just these target tokens gives 25 forward versus one reverse among 93 eligible pairs at 4B and 24 versus zero among 91 at 8B. This check ignores unrelated changes elsewhere in the sentence.

The two original sets of 15 exact cases share only four pairs. At each size, 12 came from CF-47 and three from the remaining 53. On the 83 pairs with less than two pixels of change in each flanking ink dimension, the forward and reverse counts remain 17 versus two and 17 versus zero. Averaging target accuracy over standard and altered images, the literal word request changes accuracy relative to the line request by $+1.5$ points at 4B ($-4.5$ to $+7.5$) and $-2$ at 8B ($-8$ to $+4$). Word extraction thus changes which targets are recovered, with no clear overall accuracy advantage. For the reference-free forward event, omissions account for eight and ten cases, doubled-consonant changes for seven and seven, and the remaining edits for eight and five.

\begin{table*}[t]
\caption{Agreement across twins without a reference, out of 100 pairs. The middle four columns partition pairs meeting the format rule by which outputs differ. The final two columns apply the containment requirement to the words-only and lines-only columns. The interval is for the difference of those two event rates in points.}
\label{tab:direction}\centering\small\setlength{\tabcolsep}{5pt}
\setlength{\tabcolsep}{1.8pt}\begin{tabular*}{\linewidth}{@{\extracolsep{\fill}}llrrrrrrrr@{}}
\toprule
& & &\multicolumn{4}{c}{Which outputs differ?} &\multicolumn{2}{c}{With match}&\\
\cmidrule(lr){4-7}\cmidrule(lr){8-9}
Model & Prompt & Eligible & Neither & Words & Lines & Both & Fwd. & Rev. & 95\% CI\\\midrule
VL-4B & Neutral & 99 & 48 & 34 & 6 & 11 & 32 & 2 & $[20,40]$\\
VL-4B & Literal & 97 & 29 & 31 & 5 & 32 & 23 & 2 & $[12,30]$\\
VL-8B & Neutral & 98 & 45 & 21 & 3 & 29 & 19 & 0 & $[12,27]$\\
VL-8B & Literal & 95 & 25 & 28 & 3 & 39 & 22 & 0 & $[14,30]$\\
\closetbl
\end{table*}

With literal instructions, the model distinguished the twins as words but produced identical lines containing just one reading on 23 pairs at 4B and 22 at 8B (Table~\ref{tab:direction}). The reverse occurred twice and zero times. Eight forward cases were shared. The difference between directions was 21 and 22 points. We use the resampling of Section~\ref{sec:requests}. Resampling 20 style slots instead gave intervals of 11 to 31 and 14 to 30. The direction also holds without the preservation clause.

We developed these diagnostics on this sample and compare the two directions descriptively. Longer outputs offer more opportunities for incidental variation, so the two events can have different chance rates. Even before the containment check, many more pairs differed only as words than only as lines.

\paragraph{Rendering sensitivity.}
We measured the nonwhite bounding width and height separately to the left and right of the box. In 17 pairs at least one dimension differed by two pixels or more. In the other 83 pairs the literal whole-sentence criterion held for 11 at 4B and ten at 8B. The same criterion held in three and one of 29 pairs with equal character counts, compared with 12 and 14 of the remaining 71. These post hoc splits are confounded with edit type. They motivated an additional controlled comparison.

\paragraph{New triplets.}
The triplets use the same two checkpoints and scope prompts as the original experiment. Strings, layouts and frames all changed together, so a comparison across experiments combines these effects. Two ordinary words were assigned to the anchor and comparison roles by a deterministic hash. We replaced the one differing letter with a third character in hash order, requiring the resulting string to be absent from a local English word list and pyspellchecker. The string may still occur as a name or in a different lexicon. The ordinary words and frames were constructed for the test. The positions of the target in the five frames are first, second, third and last. Repeated words and frames limit generalization.

\begin{figure}[!htbp]
\centering
\raisebox{-.5\height}{\includegraphics[width=.86\linewidth]{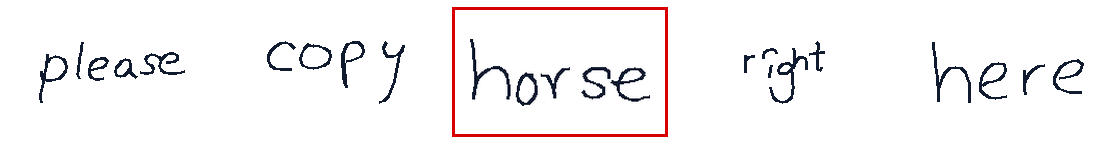}}\\
\raisebox{-.5\height}{\includegraphics[width=.86\linewidth]{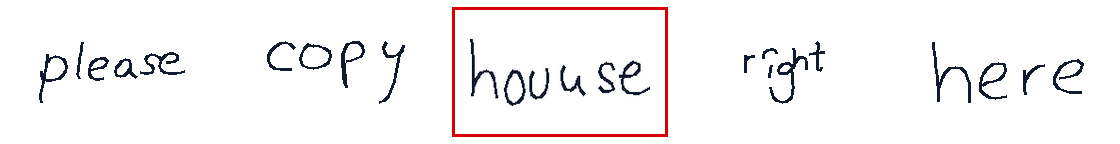}}\\
\raisebox{-.5\height}{\includegraphics[width=.86\linewidth]{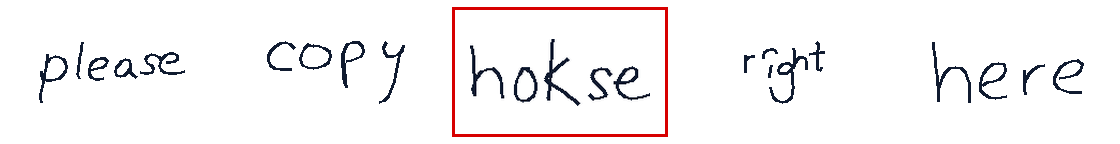}}
\caption{The first follow-up triplet. The anchor, second ordinary word and foil share the same context, letter count, target rectangle and marked region.}
\label{fig:triple}
\end{figure}

Each triplet uses a fresh seed and one of the original 20 styles. We matched each style to its original embedding row. Each style occurs three times here and five times in the original set. We render the targets separately at 24 steps and guidance 1.65 with a common seed, then rescale each target to $180\times67$ pixels within a $1120\times144$ line. The same flanks are pasted into fixed cells for all three images. Figure~\ref{fig:triple} shows the first triplet. We resample complete triplets or complete style slots for 20,000 draws, always keeping the common anchor and both comparators together. We did not remove unclear images or failures to follow the format.

With literal prompts, 56 and 59 foil pairs and 58 and 60 ordinary pairs met all four format checks at 4B and 8B. The common line included the anchor in every forward case. Both word readings matched their respective intended targets on 26 and 29 foil pairs and 36 ordinary pairs at each size. The exact sentence criterion held on two and one foil pairs and no ordinary pairs. Neutral forward events occurred on the foil side alone once at 4B and never at 8B, and never on the ordinary side alone. For a component with zero events in 60 trials, the one-sided 95\% exact binomial upper bound under independent sampling is $1-0.05^{1/60}=4.87\%$. Style reuse limits this benchmark. With neutral prompts the corresponding format counts were 58 and 59 for foils and 59 and 60 for ordinary pairs. One 4B generation and no 8B generations reached the cap. A zero-width bootstrap interval for a column with no observed events reflects the absence of variation in this sample. It does not rule out nonzero rates elsewhere.

\begin{table}[t]
\caption{New triplets. Each entry for a foil or ordinary word gives forward/reverse counts against the same anchor out of 60. Difference is foil minus ordinary forward rate in points, with paired 95\% intervals. A dash indicates no observed variation.}
\label{tab:triplets}\setup
\tbl{llrrrrr}{Model & Prompt & Foil & Ordinary & Diff. & Triplets & Styles}
4B & Neutral & 1/1 & 0/0 & 1.7 & $[0.0,5.0]$ & $[0.0,5.0]$ \\
4B & Literal & 3/0 & 0/1 & 5.0 & $[0.0,11.7]$ & $[0.0,10.0]$ \\
8B & Neutral & 0/0 & 0/0 & 0.0 & -- & -- \\
8B & Literal & 2/0 & 1/0 & 1.7 & $[-3.3,6.7]$ & $[-3.3,6.7]$ \\
\closetbl
\end{table}

Under literal prompts, 55 of 56 eligible foil pairs at 4B and 57 of 59 at 8B yielded different words, but only five and four yielded identical lines. The low forward rate reflects how rarely the lines coincided. The two models transcribed the foil at its position on 25 and 26 of 60 lines, far below the 48 and 46 hits on the second ordinary word. Yet only four foil lines per model contained the anchor at that position. Most misses were other readings. The literal forward event occurred only on the foil side in three and two triplets and only on the ordinary side in zero and one (two-sided exact McNemar $p=.25$ and $1$). Neither checkpoint showed a statistically significant difference between the two forward rates.

\paragraph{Fixed-target context test.}
\begin{table}[t]
\caption{Fixed targets, literal prompts. Eligible counts pairs meeting all format rules out of 100. W and L count distinct words and identical lines among them. F and R count forward and reverse events. Exact uses both intended words and two complete standard lines. Only gives forward events unique to the original or comparison frame. Intervals give the original minus comparison rate in points.}
\label{tab:context}\setup
\setlength{\tabcolsep}{1.5pt}\tbl{llrrrrrrrll}{Model & Frame & Eligible & W & L & F & R & Exact & Only & Pairs & Styles}
4B & Original & 98 & 62 & 65 & 25 & 0 & 12 & -- & -- & -- \\
4B & Copy & 98 & 63 & 53 & 16 & 3 & 12 & 14/5 & $[1,17]$ & $[1,17]$ \\
4B & Swapped & 99 & 66 & 52 & 18 & 3 & 12 & 17/10 & $[-3,17]$ & $[-5,18]$ \\
8B & Original & 95 & 67 & 52 & 26 & 1 & 15 & -- & -- & -- \\
8B & Copy & 93 & 69 & 36 & 15 & 2 & 11 & 18/7 & $[1,21]$ & $[2,21]$ \\
8B & Swapped & 96 & 74 & 40 & 21 & 3 & 13 & 18/13 & $[-6,16]$ & $[-6,17]$ \\
\closetbl
\end{table}

The forward event persisted in all three layouts (Table~\ref{tab:context}). From original to copy frames, counts fell by nine and eleven. Paired exact probabilities were .064 and .043. The plan specified the contrast and resampling. We added the exact tests and the .025 cutoff for two checkpoints during analysis. Neither comparison meets that cutoff. At 4B, eight of the nine net fewer cases involved at least one unintended word reading. Forward cases with both words correct changed from 13 to 12 at 4B and from 18 to 11 at 8B. Direct preservation as a word followed by an aligned candidate in the line fell from 16 to 15 and 23 to 15. Only six and five exact cases were common to both frames.

We take the original line at height 112, copy the entire target strip and center it inside a common red box six pixels wider than the wider strip. Eight white pixels above and below leave the original ink intact. Each side of the canvas fits the widest corresponding flank in the three conditions. We use \emph{please copy} or \emph{please now copy} at left and \emph{right here} at right. We render one set per style at 22 steps with the same stroke generator, and match the original ink color. On five-word lines we rotate the original flanks by one pair in ID order within style. For the eight six-word lines we rotate within length across styles. This preserves the complete multiset of flank images. The copy frame adds a written instruction that can influence the model. We varied the surrounding text without measuring its predictability.

\begin{table}[!htbp]
\caption{Fixed-target context comparison without preservation instructions. Columns follow the preceding context table.}
\label{tab:contextneutral}\setup
\setlength{\tabcolsep}{1.5pt}\tbl{llrrrrrrrll}{Model & Frame & Eligible & W & L & F & R & Exact & Only & Pairs & Styles}
4B & Original & 99 & 44 & 82 & 27 & 0 & 19 & -- & -- & -- \\
4B & Copy & 98 & 50 & 60 & 13 & 1 & 10 & 19/5 & $[5,23]$ & $[6,23]$ \\
4B & Swapped & 99 & 46 & 60 & 14 & 2 & 7 & 21/8 & $[3,23]$ & $[2,24]$ \\
8B & Original & 97 & 49 & 66 & 18 & 1 & 14 & -- & -- & -- \\
8B & Copy & 97 & 54 & 51 & 13 & 2 & 12 & 13/8 & $[-4,14]$ & $[-3,14]$ \\
8B & Swapped & 97 & 58 & 50 & 15 & 1 & 9 & 14/11 & $[-7,13]$ & $[-9,15]$ \\
\closetbl
\end{table}

Among 63 pairs with omissions or doubled-consonant edits, forward counts with preservation were 13, nine and 11 at 4B for original, copy and swapped frames. They were 18, eight and ten at 8B. The original-to-copy change compares different written strings around each target. The swapped comparison reuses each set of flanks on another item, so pair resampling does not capture all dependence across that condition. Without the preservation instruction, forward counts went from 27 to 13 and 18 to 13 for the original and copy conditions. No output reached the 64-token limit in any of the 4,800 trials. The original versus copy difference therefore also varies with checkpoint and prompt.

\subsection{Spelling choice}\label{app:2.4}
On each original unmarked line we offered the two spellings in both orders. A strict pass requires four correct decisions on a pair. Uniform independent guesses give $1/16$ success, or 2.94 expected passes on 47 pairs. Strict passes increased from 14 to 35 while free rewrites changed from 34 to 33. Neither selection of CF-47 nor the supplied spellings enters the main experiment.
\paragraph{Spelling choice without selection.}
Across all 400 line decisions, VL-4B made 278 correct choices and VL-8B made 329. We reran the spelling choices for all 100 pairs together, reusing the original free transcriptions. Of the 188 decisions per model that overlap the original 47-pair run, three changed for VL-4B and one for VL-8B. The later run gives 15 and 36 strict successes on those same pairs. We retain the original 14 and 35 for the selected sample.

\paragraph{Order and length checks.}
VL-4B chose A twice on 43 standard and 23 altered images, VL-8B on 25 and 14. The corresponding counts for B twice were zero and zero for VL-4B, two and zero for VL-8B. On 29 pairs of equal character length, VL-4B and VL-8B passed seven and 15 times, freely recovered both targets six and eight times and rewrote 20 and 21 times. Character count does not fix ink width. In the all-pairs run VL-8B passed 36 of 47 screened pairs and 17 of the remaining 53. Boxed extraction recovered both labels on 27 and seven, respectively.

\paragraph{Possible lexical alternatives.}
We repeated the comparison after excluding 16 strings found directly in a local Unix English word list or after stripping a final \emph{s}, \emph{ed} or \emph{ing} with optional restoration of final \emph{e}. This deliberately broad screen also drops malformed forms. For the remaining 84 pairs VL-4B and VL-8B passed strictly 18 and 43 times, recovered both targets freely 11 and 17 times and rewrote 62 and 58 times. The edit categories beyond omissions and doubled consonants were vowel substitution (12), insertion (9), transposition (8), ie/ei (4), consonant substitution (3) and phonetic (1).

\paragraph{Choice in the original sample.}
Sensitivity is the fraction of trials on altered images where the model chooses the altered spelling. Specificity is the corresponding accuracy on standard images. Balanced accuracy averages the two. For CF-47 balanced accuracy intervals we resample whole pairs 4,000 times. A fixed spelling preference cannot pass all four decisions. The historical mask approximates the target on altered lines. The separate mask on both twins uses the known stroke boundaries.
\begin{table}[t]
\caption{All 100 pairs. Each image has two choice trials. Strict requires all four correct per pair. Free both requires both target spellings in their respective transcriptions. Differences and paired 95\% intervals are percentage points, VL-8B minus VL-4B.}
\label{tab:choice}\setup
\tbl{lrrrl}{Outcome & VL-4B & VL-8B & Diff. & Interval}
Choice, standard & 113/200 & 157/200 & $+22$ & $[14.5,29.5]$\\
Choice, misspelled & 165/200 & 172/200 & $+3.5$ & $[-2.5,9.5]$\\
Standard, both orders & 35 & 65 & $+30$ & $[19,41]$\\
Misspelled, both orders & 71 & 79 & $+8$ & $[-1,17]$\\
Strict choice & 22 & 53 & $+31$ & $[22,40]$\\
\midrule
Free clean hit & 91 & 96 & $+5$ & $[-1,11]$\\
Free preservation & 16 & 22 & $+6$ & $[-1,13]$\\
Free rewrite & 69 & 67 & $-2$ & $[-12,8]$\\
Free both & 16 & 21 & $+5$ & $[-2,13]$\\
\midrule
Strict minus free both & 6 & 32 & $+26$ & $[14,38]$\\
\closetbl
\end{table}

On CF-47, all 14 VL-4B passes were among the 35 VL-8B passes. The models shared 28 rewrites with six and five unique, respectively. The paired differences in strict success and rewriting were $+44.7$ points ($+29.8$ to $+59.6$) and $-2.1$ ($-17.0$ to $+10.6$). Position scoring left all four rewrite totals unchanged. The all-pairs rerun gives 15 and 36 passes on those same 47 items. We keep the earlier run for CF-47 comparisons.

\paragraph{What does 23 of 35 mean?}
VL-8B rewrote 23 of its 35 strict successes and ten of its 12 failures. The marginals alone require at least $35+33-47=21$ overlaps, with 24.6 expected under independence. The observed overlap of 23 falls below that expectation. VL-4B rewrote nine of 14 strict successes. Choosing between supplied alternatives need not involve generating a faithful transcript.

\paragraph{What does passing tell us?}
Since item difficulty can affect both tasks, we compared recovery rates by choice outcome. For the matched literal word request, VL-8B recovered both targets on 29/53 strict passes and 5/47 failures. The line request yielded 17/53 and 8/47. The difference between these pass--fail gaps was 29.0 points (pair interval 10.6 to 47.7, style interval 12.5 to 45.5). At 4B the counts were 13/22 versus 16/78 for words and 7/22 versus 8/78 for lines. The gap difference was 17.0 points (pair interval $-7.3$ to 41.3).

\begin{table}[!htbp]
\caption{Forced choice on 47 line pairs. BA is balanced accuracy. Blank and Mask count the percentage of misspelling choices without the complete target. Strict requires both images correct in both orders.}
\setup
\tbl{lrrrrrrr}{Model & Sens. & Spec. & BA & 95\% CI & Blank & Mask & Strict}
Xiaomi & 50.0 & 78.7 & 64.4 & 58.5--70.7 & 42.6 & 40.4 & 9 \\
VL-2B & 57.4 & 76.6 & 67.0 & 62.2--71.8 & 25.5 & 20.2 & 5 \\
VL-4B & 89.4 & 63.8 & 76.6 & 71.3--81.4 & 62.8 & 44.7 & 14 \\
VL-8B & 94.7 & 89.4 & 92.0 & 87.8--95.7 & 44.7 & 40.4 & 35 \\
\closetbl
\end{table}

\subsection{Inspection on generated images}\label{app:2.5}
\paragraph{One more request for Qwen3-VL.}
We fixed the repeated original line as the transcript and checked it against the original word request or either rephrased line request on the same eligible pairs (Table~\ref{tab:review}). This post hoc comparison equalizes the number of requests. Generated lengths and review workload differ.

\begin{table}[t]
\caption{Additional inspection on the rephrasing run. Alerts count images, two per pair. Caught counts flagged substitutions on altered images. Clean counts flagged correct standard targets. B and C are the two line paraphrases.}
\label{tab:review}\setup
\tbl{llrrr}{Model & Second request & Alerts & Caught & Clean}
4B & Word & 59/186 & 42/70 & 8/88\\
4B & Line B & 3/186 & 0/70 & 0/88\\
4B & Line C & 9/186 & 0/70 & 0/88\\
8B & Word & 57/178 & 37/66 & 12/83\\
8B & Line B & 7/178 & 6/66 & 0/83\\
8B & Line C & 8/178 & 0/66 & 0/83\\
\closetbl
\end{table}

Asking for the word caught 42 and 31 more substitutions than line B. The recall gains were 60.0 and 47.0 points (95\% style intervals 47.9 to 71.4 and 35.6 to 58.7). The cost was 56 and 50 additional inspections in these balanced sets. The prevalence calculation below uses the eligible pairs from the initial run.

\paragraph{What if only twenty images can be checked?}
At 8B all seven line B alerts in Table~\ref{tab:review} also triggered word alerts. Six of those seven identified substitutions, compared with 37 of 57 word alerts. The higher recall of the word request came with lower yield per inspection. Moreover, eligibility in that table depends on both twins and all six requests.

We therefore evaluated each strategy separately on all 200 sentence images from the rephrasing run (Table~\ref{tab:budget}). All rules need a marked target. For a known template, we flag a length failure in either response or a disagreement at the target slot. With no template, we flag a one-token word answer absent from a line of at least two tokens. This rule ignores format failures and relaxes the earlier four-token minimum to two for use on short notebook lines. Neither strategy consults the other twin. Only evaluation uses the intended spellings.

\begin{table}[t]
\caption{Two requests per image. The original line contains 73 aligned candidate substitutions per model. Bad counts length failures routed to review. Alerts split into altered and standard images out of 100 each. Precision and recall (\%) refer to these substitutions. The last column gives expected detections in 20 inspections. Random inspection yields 7.3.}
\label{tab:budget}\setup
\tbl{llrrrrrr}{Model & Check & Bad & Alerts & Caught & Precision & Recall & At 20}
4B & Word & 7 & 55+13 & 45 & 66.2 & 61.6 & 13.2\\
4B & Line B & 5 & 4+4 & 0 & 0.0 & 0.0 & 4.6\\
4B & Line C & 4 & 11+2 & 0 & 0.0 & 0.0 & 2.7\\
4B & Absence & -- & 51+11 & 43 & 69.4 & 58.9 & 13.9\\
\midrule
8B & Word & 10 & 51+19 & 43 & 61.4 & 58.9 & 12.3\\
8B & Line B & 9 & 14+4 & 11 & 61.1 & 15.1 & 11.7\\
8B & Line C & 8 & 12+5 & 4 & 23.5 & 5.5 & 5.1\\
8B & Absence & -- & 46+16 & 40 & 64.5 & 54.8 & 12.9\\
\closetbl
\end{table}

For a fixed budget we sample uniformly among alerts, then fill any unused slots uniformly from the remaining images. These are expectations for this balanced sample. With 20 inspections, the word check found an expected 8.7 more substitutions than line B at 4B (95\% style interval 6.9 to 10.3). At 8B the difference was 0.6 ($-3.2$ to 5.5). There is no clear preference at 8B for this budget. If the altered fraction were 3\% and conditional rates transferred, only 9.5\% and 6.5\% of word alerts would identify substitutions. Rotating the initial transcript also changes the comparison. With line C as the starting point at 8B, line B finds 13.3 substitutions versus 12.6 for the original word check. Table~\ref{tab:rotation} reports all starting prompts and a length baseline.

\paragraph{Post hoc review cost.}
The numerator in the hypothetical alert yield is prevalence times the per-altered-image flagged substitution rate. The denominator adds all alerts on altered and standard images weighted by their respective shares. Thus at 4B the numerator is $.03(43/94)$ and the denominator $.03(50/94)+.97(10/94)$. At 8B the corresponding counts are 38, 44 and 15 out of 91. These estimates describe the primary run. In the wording run, style intervals for additional substitutions detected with a word request over line C were 47.9 to 71.4 and 42.6 to 69.2 points. Pair intervals were 48.5 to 71.2 and 43.9 to 68.1. Against line B, pair intervals were 48.5 to 71.2 and 35.1 to 59.4.

\paragraph{Reviewing all images.}
When at most $b$ of $N$ images can be inspected, write $a$ for alerts, $c$ for caught substitutions and $t$ for all substitutions. The expected number found is $bc/a$ for $b\leq a$ and $c+(b-a)(t-c)/(N-a)$ otherwise. This assumes random order within each group and a perfect inspection outcome. For the word check on all 200 images at hypothetical prevalence .03, precision is $.03(45)/[.03(55)+.97(13)]$ and $.03(43)/[.03(51)+.97(19)]$. Resampling 20 styles with both images and all requests together gives 95\% intervals of 6.1--15.9\% and 4.4--9.9\%. These estimates condition on the sampled frames and prompts. The rates above use a different run restricted to eligible pairs.

\begin{table}[!htbp]
\caption{Expected candidate substitutions found in 20 inspections on all 200 images from the rephrasing run. Base is the transcript prompt, Total its substitution count. Rand and Len use no second request. A, B and C refer to the original and two alternative phrasings.}
\label{tab:rotation}\setup
\setlength{\tabcolsep}{1.8pt}
\begin{tabular*}{\linewidth}{@{\extracolsep{\fill}}llrrrrrrrrr@{}}
\toprule
&&&&&\multicolumn{3}{c}{Word check}&\multicolumn{3}{c}{Line check}\\
\cmidrule(lr){6-8}\cmidrule(lr){9-11}
Model & Base & Total & Rand & Len & A & B & C & A & B & C\\\midrule
4B & A & 73 & 7.3 & 6.75 & 13.24 & 11.54 & 12.16 & -- & 4.56 & 2.73 \\
4B & B & 73 & 7.3 & 6.33 & 12.86 & 11.11 & 11.70 & 4.56 & -- & 1.97 \\
4B & C & 81 & 8.1 & 9.00 & 14.72 & 13.57 & 14.07 & 10.73 & 9.97 & -- \\
8B & A & 73 & 7.3 & 9.67 & 12.29 & 12.17 & 12.22 & -- & 11.68 & 5.13 \\
8B & B & 65 & 6.5 & 8.43 & 11.11 & 10.79 & 11.08 & 3.68 & -- & 2.50 \\
8B & C & 78 & 7.8 & 9.08 & 12.63 & 12.53 & 12.56 & 10.13 & 13.33 & -- \\
\closetbl
\end{table}

\paragraph{Choosing the transcript.}
Table~\ref{tab:rotation} rotates the starting line and the check in the same post hoc budget calculation. The one-request length baseline checks malformed lines first, then orders remaining targets by decreasing predicted token length at the expected position, breaking ties uniformly. We model perfect repair of each detected substitution without measuring human repair rates. Expected residual errors equal Total minus the reported detections. Word A on line A leaves 59.76 and 60.71 at 4B and 8B. At 8B, line B checked against word A leaves 53.89, while line C checked against line B leaves 64.67. A higher yield can accompany more residual errors because starting transcripts differ.

\section{Cross-System Examples and Scoring Guide}\label{app:3}

\begin{figure*}[!t]\centering\small

\begin{tabular}{@{}cll@{}}
\toprule
ID & Standard & Altered\\\midrule
034 & \raisebox{-.5\height}{\includegraphics[width=.438\linewidth]{art/fresh_034_own_clean.png}} & \raisebox{-.5\height}{\includegraphics[width=.438\linewidth]{art/fresh_034_own_err.png}}\\[5pt]
041 & \raisebox{-.5\height}{\includegraphics[width=.438\linewidth]{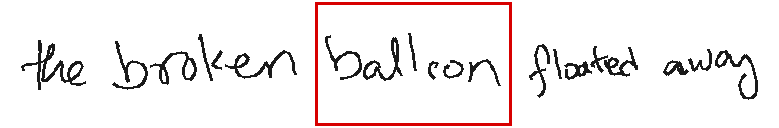}} & \raisebox{-.5\height}{\includegraphics[width=.438\linewidth]{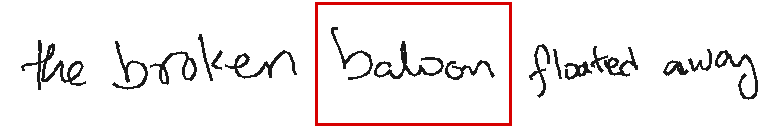}}\\[5pt]
064 & \raisebox{-.5\height}{\includegraphics[width=.438\linewidth]{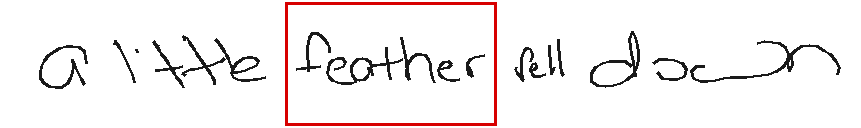}} & \raisebox{-.5\height}{\includegraphics[width=.438\linewidth]{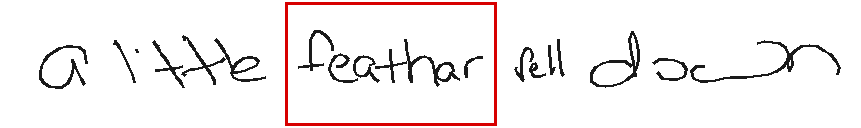}}\\[5pt]
065 & \raisebox{-.5\height}{\includegraphics[width=.438\linewidth]{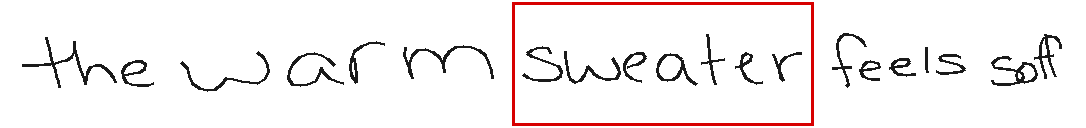}} & \raisebox{-.5\height}{\includegraphics[width=.438\linewidth]{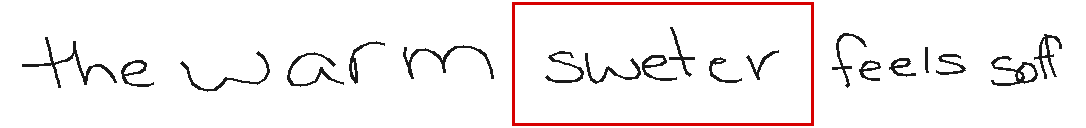}}\\
\bottomrule
\end{tabular}
\caption{These are all four new pairs for which both Qwen checkpoints returned the two intended word tokens and two complete standard lines under every matched phrasing, and Helium returned both intended words and both intended full lines under the original requests. The first three also meet that Helium criterion under every paraphrase.}\label{fig:gallery}\end{figure*}
In Fig.~\ref{fig:gallery}, the intended pairs are \emph{passenger/pasenger}, \emph{balloon/baloon}, \emph{feather/feathar} and \emph{sweater/sweter}. In the rephrasing run, 12 of 100 pairs at 4B and 11 at 8B met the exact Qwen criterion for all three phrasings. Restriction to the 49 fully recovered Helium pairs leaves ten and nine. Requiring all three phrasings of Helium too leaves nine and seven among 42 fully recovered pairs.

\paragraph{Which denominator?}
The direct comparison uses the expected target position on pairs with a single word and a full-length line for each twin (94, 91 and 100). Comparing rephrasings requires this for all six requests (93, 89 and 99). Forward, reverse and exact events retain all 100 pairs, including failures. The inspection experiment uses each of the 200 images separately. The position rule needs the known template. The absence rule uses only a one-token word response and a line of at least two tokens. Notebook miss and substitution counts use reference alignment, which is available only for retrospective evaluation.

\FloatBarrier
\section{Prompts and Implementation}\label{app:4}
\paragraph{Open-model text prompts.}
The default prompt was ``Extract the text in the image.'' The literal prompt was ``Extract the text in the image verbatim, character by character. Do NOT fix or correct any spelling mistakes, typos, or grammatical errors. Output only the exact text written.''

\paragraph{Spelling choice.}
We inserted the two alternatives in both orders into the following template. We compared the final input position's logits for the two answer tokens, assigning ties to A.
\begin{quote}\small
Look carefully at the handwritten ink. Which exact spelling is written?\\
A: \emph{first option}\\
B: \emph{second option}\\
Answer with a single letter: A or B.
\end{quote}
For masking we estimate the target interval by the character fractions before and through the word, expand by 6\% of image width on each side and fill it white. This is approximate and can cover adjacent ink or leave target fragments.

\paragraph{Controlled scope prompts.}
We used \emph{Transcribe only the word inside the red box.} or \emph{Transcribe the entire line, including the words outside the red box.} We then either inserted \emph{Preserve all spelling mistakes.} or inserted nothing. Both end with \emph{Output only the transcription.} The marked images are identical across tasks. We verified RGB digests after reconstructing every box. We used one L4 with bfloat16 weights, batches of four and a 64-token cap. No output reached it. The format check measures length only. The outcome counts include format failures. For neutral prompts the paired word-minus-line gains in both-target recovery were 21 points (13 to 29) and 12 (4 to 20). On neutral requests VL-4B and VL-8B gave distinct single-word responses and identical lines containing just one of them on 32 and 19 pairs. These checks use the same token normalization and 20,000 paired draws as the main contrasts.

\paragraph{Did the model return the line?}
With a box present, the default request is ambiguous. VL-4B returned one word on 53 standard and 54 misspelled images, including 35 of its 67 rewrites. Only two of its 11 switches have multiword output on both twins. All 200 VL-8B default responses contain at least four words. We keep all trials and focus the line interpretation on VL-8B.

\begin{table}[!htbp]
\caption{Hugging Face repositories. Checkpoint revisions are unavailable for some runs.}
\setup
\tbl{ll}{Short name & Model identifier}
Xiaomi & \nolinkurl{xiaomi-research/Xiaomi-OCR-0}\\
Qwen3.5 & \nolinkurl{Qwen/Qwen3.5-0.8B}\\

VL-2B & \nolinkurl{Qwen/Qwen3-VL-2B-Instruct}\\
VL-4B & \nolinkurl{Qwen/Qwen3-VL-4B-Instruct}\\
VL-8B & \nolinkurl{Qwen/Qwen3-VL-8B-Instruct}\\
TrOCR base & \nolinkurl{microsoft/trocr-base-handwritten}\\
TrOCR large & \nolinkurl{microsoft/trocr-large-handwritten}\\

\closetbl
\end{table}

\paragraph{Renderings.}
We used a conditional Transformer diffusion model over pen trajectories with character conditioning and writer-style embeddings. The English generator cycles over 20 style slots. For zero-based pair index $i$ the target seed is $1000+7i$. Each spelling uses 24 sampling steps and guidance 1.65. We sample the context once per pair at 22 steps and reuse those trajectories. Isolated words and lines are rasterized at heights 96 and 112 pixels. On the additional canvases we rotate neighboring crops by 180 degrees or place them to the right in the target-first condition. For upright flanks we shuffle the other clean word crops (seed 42) and draw two per side. The rotated and target-first versions use pool indices $(i+3+7k)\bmod 47$ for $k=0,\ldots,3$ at pair position $i$. We omit neighbors that would cross the boundary. For rotated layouts the baseline crop box encloses intensities below 250, leaving out faint boundary pixels in 47 small and 18 large cases. Target comparisons precede vision preprocessing.

\paragraph{Inference and scoring.}
For each model and pair we compared the two free responses with the four forced choices. For the full-sample choice, masked and notebook runs, we submitted one user turn with image then text, used the processor's chat template with a generation prompt and disabled thinking where supported. We compared the final token of A and B encoded separately without special tokens. The unmasked run retained decisions only. For masked images we also recorded the margins. For the original unmarked synthetic lines we used a 48-token limit, with batches of eight for VL-4B and four for VL-8B. The answer token IDs are 32 and 33.

Paired contrasts use sorted IDs and NumPy's default generator (seed 714). {} We used anonymous item and cluster identifiers for resampling.

\end{document}